\documentclass[letterpaper]{article} 
\usepackage[preprint]{aaai2027}  
\usepackage[hyphens]{url}  
\usepackage{graphicx} 
\usepackage{natbib}  
\usepackage{caption} 
\usepackage{algorithm}
\usepackage{algorithmic}

\usepackage{newfloat}
\usepackage{listings}
\DeclareCaptionStyle{ruled}{labelfont=normalfont,labelsep=colon,strut=off} 
\floatstyle{ruled}
\newfloat{listing}{tb}{lst}{}
\floatname{listing}{Listing}

\usepackage{booktabs}
\usepackage{amsmath, amssymb, amsthm}
\usepackage{xspace}
\usepackage{tabularx}
\usepackage{placeins}
\usepackage{quoting}
\newcommand{\std}[1]{\ensuremath{\;\pm\;\text{#1}}}
\usepackage{subfigure}
\usepackage{xcolor}
\usepackage{tikz}
\newif\ifpencilchanges
\pencilchangesfalse
\DeclareRobustCommand{\pencilchange}[1]{%
  \ifpencilchanges\textcolor{blue}{#1}\else#1\fi}
\newcommand{\pencilchangecolor}{\ifpencilchanges\color{blue}\fi}
\definecolor{lightRed}{HTML}{F8CECC}
\definecolor{redBorder}{HTML}{CC0000}
\definecolor{greenBorder}{HTML}{82B366}
\definecolor{lightGreen}{HTML}{D5E8D4}
\definecolor{blueBorder}{HTML}{6C8EBF}
\definecolor{lightBlue}{HTML}{DAE8FC}
\definecolor{lightFujiSnow}{HTML}{F1EFE8}
\definecolor{FujiSnowBorder}{HTML}{B3B1AB}
\definecolor{blackBorder}{HTML}{000000}

\DeclareRobustCommand\mybluenode{\raisebox{-2pt} {\tikz[]{\node[shape=rectangle,draw=blueBorder,fill=lightBlue,text=lightBlue,inner sep=1pt]{\footnotesize{A}};}}}
\DeclareRobustCommand\mysnownode{\raisebox{-2pt} {\tikz[]{\node[shape=rectangle,draw=FujiSnowBorder,fill=lightFujiSnow,text=lightFujiSnow,inner sep=1pt]{\footnotesize{A}};}}}

\title{Pencil-DEQ: Learning Equilibrium Equations for Neural Operators}

\author{
    \pencilchangecolor
    Yongseok Kwon\textsuperscript{\rm 1},
    Jeongwhan Choi\textsuperscript{\rm 1}\footnote{\pencilchange{Currently a Visiting Researcher at Georgia Institute of Technology.}},
    Jaehyeon Park\textsuperscript{\rm 2},\\
    Woojin Cho\textsuperscript{\rm 3},
    Kookjin Lee\textsuperscript{\rm 4},
    Noseong Park\textsuperscript{\rm 1}\ifpencilchanges
      \thanks{\pencilchange{Corresponding author.}}\else\corresponding\fi
}
\affiliations{
    \pencilchangecolor
    \textsuperscript{\rm 1}Korea Advanced Institute of Science \& Technology,
    \textsuperscript{\rm 2}SolverX,
    \textsuperscript{\rm 3}TelePIX,
    \textsuperscript{\rm 4}Arizona State University\\
    \{yongseok.kwon, noseong\}@kaist.ac.kr
}

\theoremstyle{remark}
\newtheorem{theorem}{Theorem}
\newtheorem{proposition}[theorem]{Proposition}
\newtheorem{corollary}[theorem]{Corollary}

\newtheorem{remark}[theorem]{Remark}

\newcommand{\ours}{\textsc{Pencil-DEQ}\xspace}

\newcommand{\norm}[1]{\left\lVert #1\right\rVert}

\newcommand{\NA}{--}

\begin{document}
\maketitle

\begin{abstract}
High-fidelity partial differential equation (PDE) simulations are often too expensive to run repeatedly, motivating neural operators as surrogate models. FNO-DEQ replaces an explicit stack of operator blocks with an equilibrium $z^\star=G_\theta(z^\star; h(x))$ computed by a nonlinear solver. FNO-DEQ learns the nonlinear transition $G_\theta$ but fixes the outer equilibrium equation at $z-G_\theta(z; h(x))=0$, coupling state retention, transition scaling, and lifted-input injection within a single FNO block. To address this, we propose Pencil-DEQ, which replaces this fixed outer equation with $Mz-SG_\theta(z;h(x))-Bh(x)=0$. The learnable channel operators $M$, $S$, and $B$ add less than $0.3\%$ to the FNO-DEQ parameter count. Across several steady-state PDE benchmarks, Pencil-DEQ achieves lower mean relative $L^2$ error than FNO-DEQ. We show how the effective coefficients determine the equilibrium equation and how residual factorization can affect finite forward and backward iterations. Matched controls test whether added transition capacity alone explains the gains. On Navier--Stokes at $\nu=0.01$, Pencil-DEQ achieves lower test error at every evaluated forward budget from 8 to 64 solver steps. Exact reduced-grid calculations validate the matrix-free local amplification estimator. At fixed weights, we observe different predictions for two residuals with the same roots under a finite solver budget.
\end{abstract}


\section{Introduction}

Fourier Neural Operators (FNOs)~\citep{li2021fourier,JMLR:v24:21-1524} have become a widely used neural-operator architecture~\cite{lu2021learning,azizzadenesheli2024neural} for learning solution maps of partial differential equations (PDEs), serving as surrogate models for expensive numerical PDE solvers across science and engineering.
However, their architecture does not reflect how steady-state PDEs are classically solved.
These PDEs, such as Darcy flow and steady-state Navier--Stokes equations, describe systems in which the physical quantities no longer vary with time.
Their solutions are obtained using Newton-like iterative schemes that apply the same update rule repeatedly until convergence~\cite{kelley1995iterative}.
Instead, standard FNOs use a fixed stack of explicit operator blocks, whose depth is chosen before training.
Thus, all inputs receive the same level of refinement regardless of their difficulty, and adding refinement capacity means making the model deeper and larger.

FNO-DEQ~\citep{marwah2023deep} shows that this iterative structure provides an effective inductive bias for steady-state PDEs.
Instead of making the model deeper and larger, \citet{marwah2023deep} weight-tie a single input-injected FNO block, apply it repeatedly like a solver iteration, and extend it to infinite depth as a Deep Equilibrium Model (DEQ)~\citep{bai2019deep}.
This replaces the explicit stack with an equilibrium of the shared block $z^\star = G_\theta(z^\star; h(x))$, where $h(x)$ is the lifted input and $G_\theta$ is the shared transition.
The equilibrium is computed by a nonlinear solver such as Anderson acceleration~\citep{anderson1965iterative}, and implicit differentiation~\citep{geng2021training} keeps the training memory constant while the effective depth scales to infinity.
On steady-state PDE problems, \citet{marwah2023deep} found that FNO-DEQ outperformed an FNO with four times as many parameters and was more robust to input and observation noise during training.

\paragraph{Limitation of FNO-DEQ.}
For a given lifted input, FNO-DEQ learns the nonlinear transition $G_\theta$.
The equation wrapped around the transition function, which we call the ``outer equation'', is fixed as $z-G_\theta(z; h(x))=0$.
In this equation, the state and transition output enter with fixed identity coefficients, while the lifted input affects the equilibrium only through the transition $G_\theta$.
As a result, state retention, transition scaling, and lifted-input injection are coupled within a single FNO block.
Furthermore, this outer equation shapes the computation itself, because the solver iterates on it as a residual.
In practice, FNO-DEQ runs a finite number of iterations forward and trains with truncated phantom gradients backward~\citep{marwah2023deep,geng2021training}.
Even residuals with the same roots can yield different finite solver trajectories and gradient estimates (Propositions~\ref{prop:left_equiv} and~\ref{prop:finite_budget}). We observe the forward effect directly at trained checkpoints (Section~\ref{sec:finite_computation_results}).
However, FNO-DEQ is constrained to a single fixed form and provides no way to adjust it.

\paragraph{Matrix pencils motivate learning the equilibrium equation.}
Our motivation comes from matrix pencils, which generalize $Av=\lambda v$ to $Av=\lambda Bv$ by allowing both sides of the relation to be governed by operators~\citep{gohberg2009matrix}.
This suggests a question for DEQs:
\begin{quote}
\textit{If the nonlinear transition is learned, why must the equation surrounding it remain fixed as $z=G_\theta(z;h(x))$?}
\end{quote}
Although the two problems are mathematically distinct, this analogy motivates us to reconsider the coefficients of the outer equilibrium equation.

\paragraph{Main idea.}
\ours learns how to balance the current state, the nonlinear update, and the lifted input. Its equilibrium equation is
\begin{equation}
M z^\star-SG_\theta(z^\star;h(x))-Bh(x)=0,
\label{eq:intro_pencil_deq}
\end{equation}
where $M$, $S$, and $B$ act on the state, transition output, and lifted input, respectively.
\ours generalizes FNO-DEQ by learning a broader class of outer equilibrium equations, and reduces to FNO-DEQ when $(M,S,B)=(I,I,0)$.
Implemented as spatially shared $1\times1$ channel maps, these operators add only $3C^2$ parameters and leave the remaining architecture and solver unchanged.
Learning this equation has two effects.
First, for nonsingular $M$, the effective coefficients $M^{-1}S$ and $M^{-1}B$ determine the exact equilibrium relation.
Second, the factorization through $M$, $S$, and $B$ determines the residual presented to finite computation, so factorizations sharing the same roots can still produce different finite solver trajectories.

\paragraph{\ours offers two advantages.}
First, \ours learns the outer equilibrium equation, and the learned effective coefficients differ from the standard FNO-DEQ values on all four benchmarks.
Second, the factorization through $M$, $S$, and $B$ lets us choose how to present the learned equation to the solver. Even at a fixed checkpoint, this choice affects prediction within a finite solver budget.

Both advantages come with a parameter overhead of less than $0.3\%$ and leave the rest of the architecture and solver unchanged. Across Darcy flow, two Navier--Stokes regimes, and Airfoil, \ours achieves a lower three-seed mean test relative $L^2$ error than FNO-DEQ. On Navier--Stokes at $\nu=0.01$, the improvement persists at every evaluated forward budget from $8$ to $64$ steps.

\paragraph{Contributions.}
\begin{enumerate}
    \item We propose \ours, which learns the channel operators $M$, $S$, and $B$ jointly with the FNO transition while keeping the solver fixed (Sections~\ref{sec:outer_equation}--\ref{sec:effective_coefficients}). It recovers FNO-DEQ exactly at $(I,I,0)$, adds only $3C^2$ parameters, and supports Direct and Canonical residual realizations.
    \item We distinguish the effective coefficients defining the exact equilibrium relation from the residual factorization and realization governing finite computation (Sections~\ref{sec:exact_finite}--\ref{sec:matrix_pencil_view}). The residual Jacobian $M-SJ_G$ links local forward computation, implicit differentiation, and the matrix-pencil interpretation.
    \item We evaluate \ours on four PDE benchmark settings. Matched controls test whether adding the same number of parameters to the transition reproduces the gains from learning the outer equation (Sections~\ref{sec:main_results}--\ref{sec:control_results}). A same-checkpoint comparison shows that two residual forms of the same equation yield different finite Anderson trajectories (Section~\ref{sec:finite_computation_results}).
\end{enumerate}

\begin{figure*}[t]
\centering
\subfigure[FNO]{\includegraphics[width=0.16\textwidth]{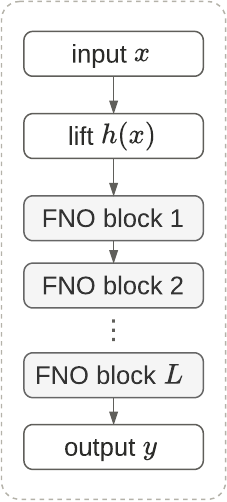}}
\hspace{1em}
\subfigure[FNO-DEQ]{\includegraphics[width=0.3\textwidth]{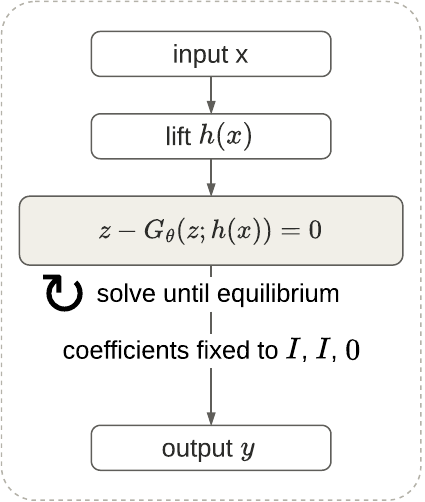}}
\hspace{1em}
\subfigure[\ours]{\includegraphics[width=0.3\textwidth]{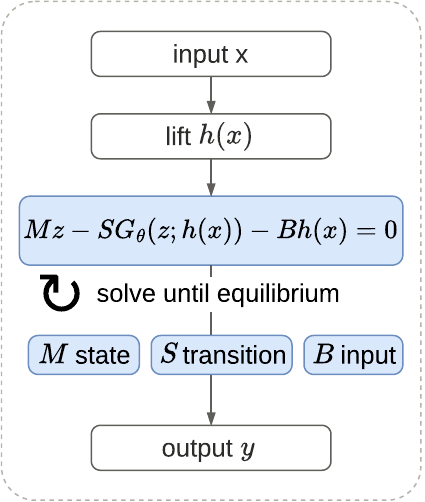}}
\caption{(a) FNO uses a finite stack of distinct blocks, (b) FNO-DEQ solves a fixed outer equation around a shared transition, and (c) \ours makes the coefficients of that equation learnable.  \mysnownode{} and \mybluenode{} denote the fixed and the learnable parts of the outer equation, respectively.}
\label{fig:pencil_model}
\end{figure*}

\section{Related Work \& Preliminaries}
\label{sec:related_work}

\paragraph{Neural operators and implicit models.}
Neural operators learn mappings between function spaces, with FNO
providing a widely used Fourier-domain architecture for parametric
PDEs~\citep{li2021fourier,JMLR:v24:21-1524,
azizzadenesheli2024neural}. DEQs instead represent hidden states as
equilibria of shared nonlinear transitions~\citep{bai2019deep,
geng2021training}. Related implicit neural operators include IFNO's
weight-shared fixed-point formulation and FNO-DEQ's solver-based
equilibrium of an input-injected FNO transition
~\citep{you2022learning,marwah2023deep}. Recent iterative-refinement
operators likewise apply learned corrections repeatedly at inference
time~\citep{liu2026iterative}. The FNO-DEQ benchmark also includes two explicit variants. FNO++ uses an input-injected FNO with an independently parameterized operator block, whereas FNO-WT forms a finite weight-tied network by repeatedly applying the shared FNO-DEQ block and differentiating through the unrolled computation. \ours differs by learning the structured outer equilibrium equation surrounding the FNO-DEQ transition.

\paragraph{Implicit equation design and numerical computation.}
Learnable or structured implicit relations have been studied through
Implicit Deep Learning, monDEQ, and MDEQ
~\citep{elghaoui2021implicit, winston2020monotone, bai2020multiscale},
while Jacobian regularization, learned equilibrium solvers, phantom
gradients, and Jacobian-free backpropagation address stability,
forward solution, or approximate differentiation
~\citep{pmlr-v139-bai21b, bai2021neural, geng2021training,
fung2022jfb}. Anderson and Broyden-type methods accelerate prescribed
equations~\citep{anderson1965iterative, walker2011anderson,
broyden1965class, kelley1995iterative, fang2009two, toth2015convergence}. \citet{bai2021neural} learn solver initialization and updates for a given equation. In \ours, we keep Anderson acceleration fixed and learn the outer coefficients jointly with the FNO transition.

\paragraph{Matrix pencils.}
A matrix pencil $A-\lambda B$ generalizes $A-\lambda I$~\citep{gohberg2009matrix}. In \ours, the weighted transition and state terms have Jacobians $SJ_G$ and $M$ at equilibrium, where $J_G=D_zG_\theta$. Together they define the local pencil $SJ_G-\lambda M$ (Section~\ref{sec:matrix_pencil_view}).

\section{Proposed Method}
\label{sec:method}

\subsection{Pencil-DEQ Equation}
\label{sec:outer_equation}

Let $h=h(x)$ be the lifted input and $G_\theta(z;h)$ the shared FNO block. The FNO-DEQ residual is
\begin{equation}
R_0(z;x):=z-G_\theta(z;h(x)).
\label{eq:canonical}
\end{equation}
For $P=(M,S,B)$, we define the \emph{Direct} residual
\begin{equation}
R_P(z;x):=Mz-SG_\theta(z;h(x))-Bh(x).
\label{eq:pencil_deq}
\end{equation}

Each of $M,S,B\in\mathbb R^{C\times C}$ acts on the $C$ channels at each spatial location. We initialize $P=(I,I,0)$, so the initial residual is exactly $R_0$. We retain the FNO-DEQ lifting map, shared block, decoder, and Anderson solver. We train the three matrices jointly with the backbone using the same weight decay. At $C=32$, they add $3{,}072$ parameters.

\subsection{Fixed-Point Realization}
\label{sec:fixed_point_realization}

For a relaxation parameter $\tau_f>0$, the Direct residual induces the fixed-point map
\begin{equation}
\begin{aligned}
T_{\tau_f,P}^{\mathrm{dir}}(z;x)
&:=z-\tau_fR_P(z;x)\\
&=(I-\tau_fM)z
  +\tau_fS G_\theta(z;h(x))
  +\tau_fB h(x).
\end{aligned}
\label{eq:pencil_solver_map}
\end{equation}
The fixed points are precisely the roots of $R_P$,
\begin{equation}
R_P(z^\star;x)=0
\quad\Longleftrightarrow\quad
T_{\tau_f,P}^{\mathrm{dir}}(z^\star;x)=z^\star.
\label{eq:root_fixed_point_equivalence}
\end{equation}
Figure~\ref{fig:pencil_model}(b, c) compares the two equilibrium models. Setting $\tau_f=1$ and $P=(I,I,0)$ in Eq.~\eqref{eq:pencil_solver_map} recovers the FNO-DEQ update $G_\theta(z;h(x))$. The Direct map uses matrix products and works even when $M$ is singular.

When $M$ is nonsingular, define the effective coefficients
\begin{equation}
\bar S:=M^{-1}S,
\qquad
\bar B:=M^{-1}B.
\label{eq:effective_coefficients}
\end{equation}
The Canonical fixed-point map is
\begin{equation}
T_{\tau_f,P}^{\mathrm{can}}(z;x)
:=(1-\tau_f)z
+\tau_f\bar S G_\theta(z;h(x))
+\tau_f\bar B h(x).
\label{eq:left_solver_map}
\end{equation}
The two maps have the same fixed points. Away from a root, Direct subtracts $\tau_f R_P$ from $z$, while Canonical subtracts $\tau_f M^{-1}R_P$. This difference changes the updates available to the solver.

\subsection{Effective Coefficients and Residuals}
\label{sec:effective_coefficients}

For nonsingular $M$, the \emph{Canonical} residual is $M^{-1}R_P$, or equivalently
\begin{equation}
R_P^{\mathrm{can}}(z;x)
:=z-\bar S G_\theta(z;h(x))-\bar B h(x).
\label{eq:left_normalized_residual}
\end{equation}
For fixed $G_\theta$ and $h$, the roots depend on $P$ only through $(\bar S,\bar B)$. In fact, the Canonical equation is a standard DEQ with the following transition, where $\phi=(\bar S,\bar B)$.
\begin{equation}
\widetilde G_{\theta,\phi}(z;h)
:=
\bar S G_\theta(z;h)+\bar B h.
\end{equation}
We call the choice of $(M,S,B)$ a \emph{factorization} of this relation. For any invertible channel map $Q$, replacing $(M, S, B)$ by $(QM, QS, QB)$ leaves $(\bar S,\bar B)$ unchanged but replaces $R_P$ by $QR_P$. Thus the two triples yield the same roots. The converse need not hold, since different effective coefficients can give the same roots.

For a given triple, the \emph{realization} is the residual we pass to the solver, either Direct or Canonical. We implement Canonical with differentiable linear solves and use it only when $M$ is numerically nonsingular. We select the realization on validation data (Section~\ref{sec:protocol}).

\begin{table*}[t]
\centering
\small
\begin{tabular}{lllcl}
\toprule
Model & Residual & Residual Jacobian & Added parameters & What changes \\
\midrule
FNO-DEQ & $z-G$ & $I-J_G$ & $0$ & Baseline \\
Adapter-DEQ & $z-G_A$ & $I-J_{G_A}$ & $3C^2$ & Transition capacity \\
Root-map-only & $z-SG-Bh$ & $I-SJ_G$ & $2C^2$ & Coefficients of the block output and input \\
Diagonal & $D(z-G)$ & $D(I-J_G)$ & $C$ & Diagonal scaling that preserves roots \\
\cmidrule(lr){1-5}
\ours & $Mz-SG-Bh$ & $M-SJ_G$ & $3C^2$ & Coefficients of all three terms \\
\bottomrule
\end{tabular}
\caption{Control models. Here $G=G_\theta(z;h)$, $G_A$ is the adapted block in Eq.~\eqref{eq:adapter_transition}, and $J_G$ and $J_{G_A}$ are their Jacobians with respect to $z$. Parameter counts are relative to FNO-DEQ at width $C$.}
\label{tab:control_definitions}
\end{table*}

\subsection{Exact Equivalence and Finite-Budget Dependence}
\label{sec:exact_finite}

\begin{proposition}[Exact left-equivalence]
\label{prop:left_equiv}
Let $R(z;\eta)$ and $Q(\eta)$ be continuously differentiable. Suppose $Q$ is nonsingular and independent of $z$, and set $\widetilde R(z;\eta)=Q(\eta)R(z;\eta)$. The zero sets coincide. The exact Newton corrections agree wherever $D_zR$ is nonsingular. Near a common root with nonsingular $D_zR$, both equations define the same locally unique differentiable root branch. Its sensitivity to $\eta$ and the gradient through that branch of any common differentiable loss agree. The damped residual maps have Jacobians $I-\tau D_zR$ and $I-\tau QD_zR$, respectively.
\end{proposition}

For nonsingular $M$, take $R=R_P^{\mathrm{can}}$ and $Q=M$. The exact root is preserved, but the two update Jacobians can differ. At an equilibrium $z^\star$, define
\begin{align}
J_G&:=D_zG_\theta(z^\star;h(x)),\\
A_P&:=D_zR_P(z^\star;x)=M-SJ_G.
\label{eq:local_operator}
\end{align}
If $A_P$ is nonsingular, implicit differentiation of a loss $L$ through the root requires solving the adjoint system
\begin{equation}
A_P^\top v=\nabla_zL.
\label{eq:adjoint_system}
\end{equation}

\begin{proposition}[Finite-iteration identity and conditional decay]
\label{prop:finite_budget}
Let $A$ be nonsingular, $g$ a vector, $\tau>0$, and $K\ge1$ an integer. Define
\begin{equation}
v^\star:=A^{-\top}g,
\qquad
v_K:=\tau\sum_{j=0}^{K-1}(I-\tau A^\top)^jg.
\end{equation}
Then
\begin{equation}
v^\star-v_K
=
(I-\tau A^\top)^K v^\star,
\label{eq:finite_adjoint_identity}
\end{equation}
and hence
\begin{equation}
\norm{v_K-v^\star}_2
\le
\norm{I-\tau A}_2^K\norm{v^\star}_2.
\label{eq:finite_adjoint_bound}
\end{equation}
The error decays geometrically if $\norm{I-\tau A}_2<1$. Under the transformation in Proposition~\ref{prop:left_equiv}, replace $A$ by $QA$.
\end{proposition}
For Eq.~\eqref{eq:adjoint_system}, take $A=A_P$ and $g=\nabla_z L$. The bound depends on the residual Jacobian even when the exact gradient is unchanged. Appendix~\ref{app:theory} gives proofs, local bounds, and results for inexact differentiation.

\subsection{Local Matrix-Pencil View}
\label{sec:matrix_pencil_view}

The linearized state and transition terms define the local matrix pencil
\begin{equation}
\mathcal P_\star(\lambda):=SJ_G-\lambda M.
\label{eq:local_pencil}
\end{equation}
The generalized eigenvectors $v\ne0$ satisfy
\begin{equation}
SJ_Gv=\lambda Mv.
\label{eq:generalized_local_modes}
\end{equation}
Evaluating at $\lambda=1$ recovers the residual Jacobian up to sign,
\begin{equation}
A_P=-\mathcal P_\star(1).
\end{equation}
Thus a relaxed Direct step has local Jacobian $I-\tau_f A_P$, while the adjoint system uses $A_P^\top$. The pencil describes this local linearization. We measure the behavior of the accelerated nonlinear solver separately.

\begin{table*}[ht!]
\centering
\small
\begin{tabular}{lcccccc}
\toprule
Dataset & FNO & FNO++ & FNO-WT & FNO-DEQ & \ours & Gain \\
\midrule
Darcy ($\times10^{-3}$)
& $8.24 \pm 0.25$
& $7.63 \pm 0.26$
& $\mathbf{5.66 \pm 0.14}$
& $5.80 \pm 0.08$
& $5.74 \pm 0.31$
& $+1.1\%$ \\
NS $\nu=0.01$ ($\times10^{-1}$)
& $2.62 \pm 0.66$
& $2.49 \pm 0.02$
& $3.97 \pm 1.03$
& $1.02 \pm 0.08$
& $\mathbf{0.95 \pm 0.03}$
& $+7.0\%$ \\
NS $\nu=0.001$ ($\times10^{-1}$)
& $5.31 \pm 4.08$
& $2.72 \pm 0.02$
& $2.44 \pm 0.35$
& $1.35 \pm 0.06$
& $\mathbf{1.32 \pm 0.02}$
& $+2.4\%$ \\
Airfoil ($\times10^{-2}$)
& $4.96 \pm 1.43$
& $3.36 \pm 0.32$
& $3.47 \pm 0.46$
& $3.89 \pm 0.34$
& $\mathbf{3.00 \pm 0.61}$
& $+22.9\%$ \\
\bottomrule
\end{tabular}
\caption{Test relative $L^2$ error (mean $\pm$ sample SD over three seeds). Gain is the percent reduction in mean error from FNO-DEQ. The lowest means are in bold. \ours ranks first on both NS benchmarks and Airfoil, and FNO-WT on Darcy.}
\label{tab:main_results}
\end{table*}

\begin{table*}[!hbt]
\centering
\small
\setlength{\tabcolsep}{5pt}
\begin{tabular}{lcccccc}
\toprule
Model & Added parameters & Parameters & Overhead & Time (ms/sample) & Train peak (MB) & Inference peak (MB) \\
\midrule
FNO-DEQ
& $0$
& $1{,}188{,}385$
& $0.000\%$
& $10.944$
& $2567.63$
& $2458.93$ \\
\ours
& $3C^2$
& $1{,}191{,}457$
& $0.259\%$
& $12.497$
& $3070.03$
& $2606.94$ \\
\bottomrule
\end{tabular}
\caption{
Cost on Navier--Stokes ($\nu=0.01$, $K=16$). Time is per-sample inference time. Memory is peak GPU allocation during training or inference. We time the budget sweep separately.
}
\label{tab:main_cost}
\end{table*}

\subsection{Control Models}
\label{sec:controls}

Table~\ref{tab:control_definitions} separates three changes to FNO-DEQ. First, Adapter-DEQ adds exactly as many parameters as \ours but keeps the outer equation fixed. It replaces $G_\theta$ with
\begin{equation}
G_A(z;h)
:=G_\theta(z;h)+W_2\sigma\!\left(W_1G_\theta(z;h)\right),
\label{eq:adapter_transition}
\end{equation}
where $\sigma$ is GELU. Both maps are bias-free. We initialize $W_2$ to zero. A width of $3C/2$ adds $3C^2$ parameters.

Second, Root-map-only fixes $M=I$ and learns $S,B$. It can represent any Canonical equation by taking $S=\bar S$ and $B=\bar B$. Its comparison with \ours tests the effect of the extra factor $M$ on training and finite inference.

Third, Diagonal jointly trains the backbone and a nonsingular factor $D=\operatorname{diag}(e^\gamma)$ multiplying $z-G_\theta$. Changing $D$ preserves the roots for a fixed backbone. We also train variants that learn only one of $M,S,B$ and keep the other two at their initial values, as detailed in Appendix~\ref{app:control_implementation}.

\section{Experiments}
\label{sec:experiments}

\subsection{Experimental Protocol}
\label{sec:protocol}

\paragraph{Benchmarks.}
We use Darcy flow and steady-state Navier--Stokes (NS) at $\nu\in\{0.01,0.001\}$ from the FNO-DEQ benchmark~\citep{marwah2023deep}, along with the NACA Airfoil benchmark from Geo-FNO~\citep{li2023fourier}. Validation and test sets are disjoint. Appendix~\ref{app:data_details} gives the splits and preprocessing.

\paragraph{Training and evaluation.}
For the main four-benchmark comparison, we train each model with three seeds, matching the data, preprocessing, optimizer schedule, and training budget per run within each benchmark.   We use the FNO-DEQ implementations of FNO++ and FNO-WT described in Appendix~\ref{app:control_implementation}. Unless otherwise stated, \ours uses the same hyperparameters as FNO-DEQ. Only the three channel maps are added.

For each test example, we measure the relative $L^2$ error $\norm{\widehat y-y}_2/(\norm{y}_2+\varepsilon)$ between prediction $\widehat y$ and target $y$. We average over examples within each seed, then report the mean and sample standard deviation across seeds.

\paragraph{Solver budgets.}
The implicit models use Anderson acceleration with zero initialization, history size $5$, and $\tau_f=1$. The forward budget $K$ caps the number of map evaluations. The solver may stop earlier and returns the visited state with the smallest monitored residual. We set $K=16$ on both NS benchmarks and $K=32$ on Darcy and Airfoil, as detailed in Appendix~\ref{app:training_solver}.

\paragraph{Model selection.}
For each model and seed, we select the checkpoint with the lowest validation relative $L^2$ error. For \ours, we apply this rule separately to Direct and Canonical. We then choose one realization per benchmark by comparing the two mean validation errors across the three seeds. We fix this choice before test evaluation. This rule, detailed in Appendix~\ref{app:realization_selection}, selects Canonical for Darcy and Airfoil and Direct for both NS settings.

\paragraph{Post-training comparisons.}
On NS ($\nu=0.01$), we fix the selected checkpoints. We use test data for the forward-budget sweep and paired validation samples to compare residuals and backward approximations. Within each experiment, we measure inference time and compute overhead relative to FNO-DEQ as described in Appendix~\ref{app:compute_environment}.

\subsection{Predictive Accuracy and Fixed-Budget Cost}
\label{sec:main_results}

Table~\ref{tab:main_results} shows lower mean test error for \ours than for FNO-DEQ on all four benchmarks. The reduction ranges from $1.1\%$ on Darcy to $22.9\%$ on Airfoil. \ours has the lowest mean on Airfoil and both NS settings. FNO-WT has the lowest mean on Darcy.

\pencilchange{In a separate five-seed evaluation reported in Appendix~\ref{app:five_seed_accuracy}, the mean error reductions relative to FNO-DEQ are $9.1\%$ and $5.2\%$ on NS at $\nu=0.01$ and $0.001$, $1.9\%$ on Darcy, and $23.2\%$ on Airfoil. \ours has lower error in four of five seed pairs on each NS setting and Darcy, and in all five on Airfoil.}

Table~\ref{tab:main_cost} shows the cost at $K=16$ on NS ($\nu=0.01$). The three maps add $0.259\%$ more parameters. Applying them at each step increases inference time by $14.2\%$ and peak inference memory by $6.0\%$, as reported in Appendix~\ref{app:cost_results}.

\subsection{Accuracy-Time Trade-off}
\label{sec:solver_budget_results}

\begin{figure}[t!]
\centering
\includegraphics[width=0.875\columnwidth]{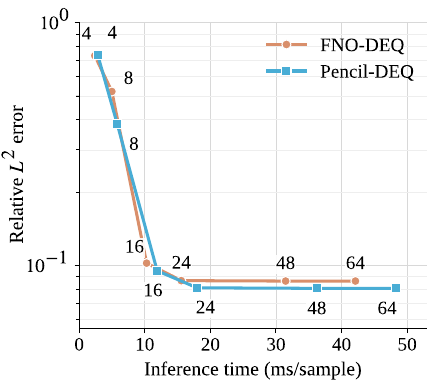}
\caption{On NS ($\nu=0.01$), \ours at $K=24$ is faster and more accurate than FNO-DEQ at $K=48$.}
\label{fig:l2_error_per_time}
\end{figure}

\begin{table}[t!]
\centering
\small
\begin{tabular}{lcc}
\toprule
Model & Test relative $L^2$ & $E_{16}$ \\
\midrule
FNO-DEQ
& $0.1024 \pm 0.0081$
& $0.0974 \pm 0.0030$ \\
Adapter-DEQ
& $0.0993 \pm 0.0085$
& $0.0951 \pm 0.0134$ \\
Root-map-only
& $0.0997 \pm 0.0076$
& $0.0920 \pm 0.0020$ \\
Diagonal
& $0.1069 \pm 0.0092$
& $0.0983 \pm 0.0058$ \\
\cmidrule(lr){1-3}
\ours
& $\mathbf{0.0953 \pm 0.0028}$
& $\mathbf{0.0895 \pm 0.0019}$ \\
\bottomrule
\end{tabular}
\caption{
Controls on NS ($\nu=0.01$, $K=16$). The first error column uses the test set. $E_{16}$ measures mean relative $L^2$ error on the validation subset at the same budget.
}
\label{tab:matched_controls}
\end{table}

Figure~\ref{fig:l2_error_per_time} compares $K\in\{4,8,16,24,48,64\}$ on NS ($\nu=0.01$). At equal $K$, \ours takes longer per sample. FNO-DEQ has slightly lower error at $K=4$. \ours has lower error at every other tested budget, with reductions of $6.6$--$7.0\%$ for $K\ge16$.

At $K=48$ and $64$, mean errors round to $0.0864$ for FNO-DEQ and $0.0806$ for \ours.

Using fewer steps can offset the extra cost. At $K=24$, \ours reaches $0.0810$ in $17.98$\,ms per sample, compared with $0.0864$ in $31.47$\,ms for FNO-DEQ at $K=48$. Appendix~\ref{app:solver_budget_full} reports the full sweep.

\subsection{Matched and Structural Controls}
\label{sec:control_results}

\paragraph{Matched controls.}
Table~\ref{tab:matched_controls} reports errors on NS ($\nu=0.01$). Adapter-DEQ lowers test error from $0.1024$ to $0.0993$. At the same parameter count as Adapter-DEQ, \ours reaches $0.0953$. For nonsingular $M$, Root-map-only and \ours represent the same class of equilibrium equations but differ in $E_{16}$ ($0.0920$ vs.\ $0.0895$).

\pencilchange{Under a $15$\,ms per-sample budget on Airfoil, \ours achieves $21.9\%$ lower mean test error than Adapter-DEQ. The two models take $14.17$ and $14.45$\,ms per sample, respectively, as reported in Appendix~\ref{app:airfoil_dec2_runtime}.}

\paragraph{Single-component controls.}
Learning $B$ alone lowers mean error on NS at $\nu=0.01$, while learning $M$ alone helps on Airfoil. Learning $S$ alone improves none of the three means. Only the full model improves on FNO-DEQ in both NS settings (Table~\ref{tab:structural_ablation_main}). In the separate timing study reported in Appendix~\ref{app:additional_components}, inference costs rise by about $7\%$ for $B$-only, $11$--$12\%$ for $M$-only or $S$-only, and $16\%$ for \ours.

\begin{table}[t]
\centering
\small
\setlength{\tabcolsep}{1.5pt}
\renewcommand{\std}[1]{\ensuremath{\,\pm\,\text{#1}}}
\begin{tabular}{@{}lccc@{}}
\toprule
Model & NS $\nu=0.01$ & NS $\nu=0.001$ & Airfoil \\
\midrule
FNO-DEQ
& 0.1024\std{0.0081}
& 0.1351\std{0.0058}
& 0.0389\std{0.0034} \\
$M$-only
& 0.1068\std{0.0064}
& 0.1418\std{0.0076}
& 0.0354\std{0.0048} \\
$S$-only
& 0.1027\std{0.0059}
& 0.1363\std{0.0038}
& 0.0405\std{0.0055} \\
$B$-only
& 0.0961\std{0.0034}
& 0.1411\std{0.0087}
& 0.0402\std{0.0062} \\
\cmidrule(lr){1-4}
\ours
& \textbf{0.0953\std{0.0028}}
& \textbf{0.1318\std{0.0021}}
& \textbf{0.0300\std{0.0061}} \\
\bottomrule
\end{tabular}
\caption{Test relative $L^2$ error in single-component ablations. Only the full model improves on FNO-DEQ in both NS settings.}
\label{tab:structural_ablation_main}
\end{table}

\paragraph{\pencilchange{Additional tasks and DEQ backbones.}}
\pencilchange{Compared with FNO-DEQ, \ours lowers test relative $L^2$ error from $0.00871$ to $0.00800$ on time-dependent Plasticity and from $0.0481$ to $0.0468$ on Elasticity. On CIFAR-10~\citep{krizhevsky2009learning}, adding the learned outer equation to MDEQ~\citep{bai2020multiscale} lowers three-seed mean top-1 error from $14.99\%$ to $14.81\%$. On Airfoil, our DEQ adaptation of Transolver~\citep{wu2024transolver} obtains $0.02729$ and its \ours variant obtains $0.02570$. Appendix~\ref{app:additional_transfer_checks} gives the settings.}

\section{Analyses}
\label{sec:analysis}

\subsection{Learned Effective Equations}
\label{sec:learned_effective_equations}

Left-multiplying the FNO-DEQ residual by any nonsingular $Q$ gives $(M,S,B)=(Q,Q,0)$ and leaves $(\bar S,\bar B)=(I,0)$. On Darcy and Airfoil, both $\norm{\bar S-I}_F$ and $\norm{\bar B}_F$ are positive (Table~\ref{tab:effective_coefficients_main}). Thus no such $Q$ explains the learned coefficients, although the roots may still coincide. Both norms and the reduction in test error relative to FNO-DEQ are larger on Airfoil.

\begin{table}[t]
\centering
\small
\begin{tabular}{lcc}
\toprule
Dataset & $\norm{M^{-1}S-I}_F$ & $\norm{M^{-1}B}_F$ \\
\midrule
Darcy & $2.79 \pm 0.21$ & $0.57 \pm 0.08$ \\
Airfoil & $7.70 \pm 0.33$ & $3.09 \pm 1.14$ \\
\bottomrule
\end{tabular}
\caption{
Deviations from the FNO-DEQ coefficients at the selected Canonical checkpoints. Both norms vanish for a common nonsingular left factor.
}
\label{tab:effective_coefficients_main}
\end{table}

At every selected checkpoint, $M$ is numerically nonsingular. Appendix~\ref{app:operator_telemetry} reports per-seed results, singular values, and condition numbers. On NS, Direct requires no linear solve with $M$, so the effective coefficients serve only as diagnostics.

\subsection{Exact Roots and Finite Residual Realizations}
\label{sec:finite_computation_results}

We first test root invariance under diagonal rescaling. We then hold the trained weights fixed and change only the residual supplied to Anderson acceleration.

\begin{table}[t]
\centering
\small
\setlength{\tabcolsep}{2.5pt}
\begin{tabular}{lccc}
\toprule
Quantity & Mean & Max. & $<10^{-8}$ \\
\midrule
State $\Delta_z$
& $9.29\times10^{-10}$
& $3.33\times10^{-9}$
& $100\%$ \\
Prediction $\Delta_y$
& $2.18\times10^{-10}$
& $1.02\times10^{-9}$
& $100\%$ \\
Rel. $L^2$ error difference
& $4.97\times10^{-11}$
& $7.45\times10^{-9}$
& $100\%$ \\
\bottomrule
\end{tabular}
\caption{Frozen-Diagonal check. After residual rescaling, all differences in state, prediction, and relative $L^2$ error are below $10^{-8}$.}
\label{tab:root_invariance_main}
\end{table}

\begin{figure}[t!]
\centering
\subfigure[Prediction error $E_K$]{\includegraphics[width=0.45\columnwidth]{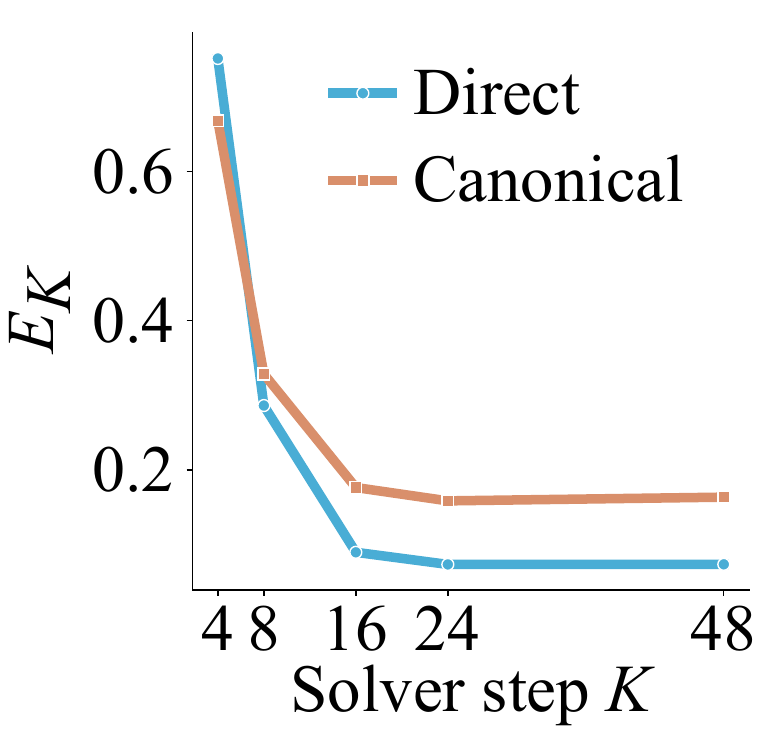}}
\hfill
\subfigure[Distance to root $d_{\mathrm{eq}}(K)$]{\includegraphics[width=0.45\columnwidth]{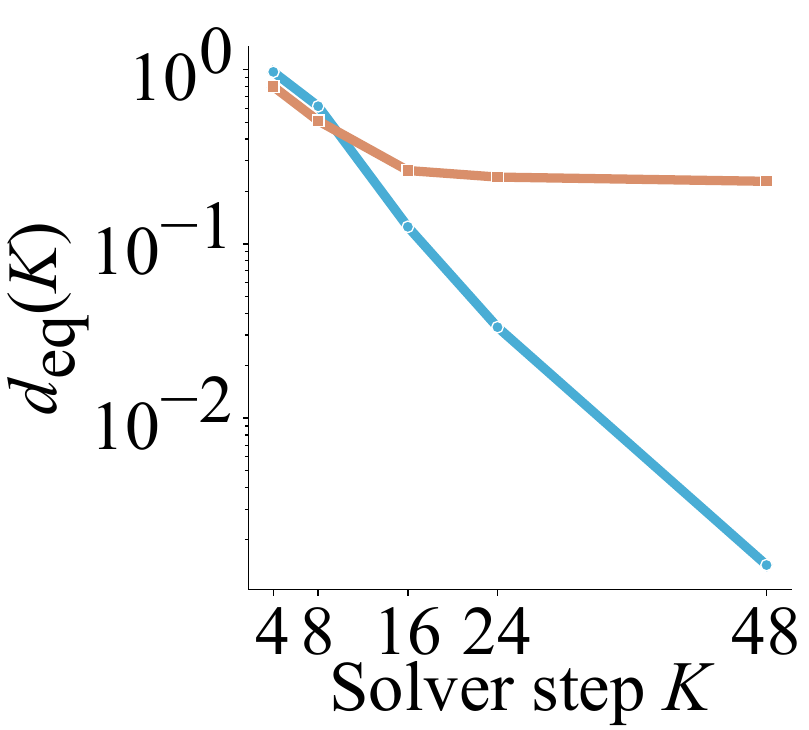}}
\caption{
Direct and Canonical at fixed weights on NS ($\nu=0.01$). (a) uses all $150$ validation sample--checkpoint pairs. (b) uses the $133$ pairs with a validated Direct root as the common reference.
}
\label{fig:direct_vs_left_model}
\end{figure}

In the Frozen-Diagonal check, we freeze an FNO-DEQ predictor and optimize only the nonsingular factor $D=\operatorname{diag}(e^\gamma)$ multiplying its residual.
The equilibrium state, prediction, and relative $L^2$ error change by less than $10^{-8}$ (Table~\ref{tab:root_invariance_main}), consistent with Proposition~\ref{prop:left_equiv}.

Figure~\ref{fig:direct_vs_left_model} compares Direct and Canonical at the same trained \ours checkpoints on Navier--Stokes ($\nu=0.01$) under identical Anderson settings. Because $R_P^{\mathrm{can}}=M^{-1}R_P$ and the evaluated $M$ matrices are nonsingular, switching the residual supplied to the solver preserves the exact roots. Under the strict reference protocol, Direct meets the native relative residual tolerance of $10^{-10}$ on $133$ of the $150$ sample--checkpoint pairs. All Canonical runs reach the cap of $512$ evaluations without meeting that tolerance.

\pencilchange{We compare prediction error on all $150$ pairs and distance to the same reference root on the $133$ pairs with a validated Direct root. At $K=4$, Canonical has lower mean prediction error and lies closer on average to the reference root. At $K=8$, Direct has lower mean prediction error but remains farther from the root. At $K\in\{16,24,48\}$, Direct has lower means on both metrics. At $K=16$, switching only the residual from Direct to Canonical raises the mean validation error from $0.0895$ to $0.1764$.}

For a given history $\{z_i\}$, write $r_\alpha=\sum_i\alpha_i R_P(z_i;x)$ with $\sum_i\alpha_i=1$. At $\tau_f=1$, the residual term in Anderson's least-squares objective is $\|r_\alpha\|_2^2$ for Direct and $\|M^{-1}r_\alpha\|_2^2$ for Canonical. The two realizations can therefore assign different mixing weights to the same iterates. Appendix~\ref{app:frozen_root_invariance} reports the numerical comparisons at $K\in\{16,24,48\}$ and the full strict reference results. \pencilchange{Appendix~\ref{app:airfoil_dec2_solver_audit} reports how many Airfoil samples reached each of four residual tolerances for each seed.}

\subsection{Backward Approximation}
\label{sec:backward_analysis}

The residual Jacobian $A_P=M-SJ_G$ also defines the implicit adjoint system. We ask whether lower prediction error coincides with a more accurate phantom gradient and how the approximation changes with the backward budget.

On NS ($\nu=0.01$), the reference adjoint solver converges for both models on all $50$ paired validation samples per seed. Table~\ref{tab:compact_backward} reports the training setting $K_{\rm bwd}=3$ and the first evaluated budget at which the ordering of the mean errors reverses, $K_{\rm bwd}=16$. At the training budget, FNO-DEQ has lower mean adjoint and parameter-gradient errors. The prediction improvement of \ours therefore occurs despite a less accurate three-step phantom-gradient approximation.

Increasing the backward budget from $3$ to $8$ reduces both errors for both models, with FNO-DEQ retaining the lower means. At $K_{\rm bwd}=16$, the errors increase for both models, but the increase is much sharper for FNO-DEQ. At this budget, \ours has lower mean errors and smaller variation across seeds. At $24$ and $48$ steps, both errors continue to grow much more slowly for \ours than for FNO-DEQ. Appendix~\ref{app:backward_results} reports the high-accuracy reference results and the full sweep.

\begin{table}[t]
\centering
\small
\begin{tabular}{rcc}
\toprule
$K_{\rm bwd}$ & Adjoint error & Gradient error \\
\midrule
\multicolumn{3}{c}{FNO-DEQ} \\
\cmidrule(lr){1-3}
$3$
& $\mathbf{0.6491 \pm 0.0205}$
& $\mathbf{0.5038 \pm 0.0211}$ \\
$16$
& $0.6916 \pm 0.7723$
& $1.2104 \pm 1.8443$ \\
\cmidrule(lr){1-3}
\multicolumn{3}{c}{\ours} \\
\cmidrule(lr){1-3}
$3$
& $0.6944 \pm 0.0464$
& $0.6233 \pm 0.0693$ \\
$16$
& $\mathbf{0.5226 \pm 0.2043}$
& $\mathbf{0.8455 \pm 0.3778}$ \\
\bottomrule
\end{tabular}
\caption{Phantom-gradient approximation on NS ($\nu=0.01$). Bold marks the smaller mean error at each backward budget. Training uses three steps. The ordering first reverses at $K_{\rm bwd}=16$ in our sweep.}
\label{tab:compact_backward}
\end{table}

\subsection{Estimator Validation}
\label{sec:estimator_validation}

The norm $\norm{I-\tau_fA_P}_2$ measures the largest local amplification in one unaccelerated Direct step. The finite-adjoint bound uses the same expression with the backward damping in place of $\tau_f$. At the full problem resolution, $A_P$ is too large to materialize, so we compute this quantity with matrix-free Jacobian-vector and vector-Jacobian products.
To validate that computation, we repeat it on reduced grids where the full Jacobian can be formed and the norm obtained by an exact singular-value calculation.

As shown in Table~\ref{tab:main_estimator_validation}, the maximum relative error is $4.57\times10^{-8}$ with $100\%$ success.
At full resolution, the estimated amplification is $11.883\pm1.506$ for FNO-DEQ and $10.700\pm1.492$ for \ours.
Although the mean is about $10\%$ lower for \ours, both values exceed one at $\tau_f=1$, so the measurement does not certify contraction of the unaccelerated residual map for either model.
We use this norm to characterize a single local step and measure the finite Anderson trajectories directly in Sections~\ref{sec:solver_budget_results} and~\ref{sec:finite_computation_results}. The remaining reduced-grid checks are reported in Appendix~\ref{app:estimator_audit}.

\begin{table}[t]
\centering
\small
\setlength{\tabcolsep}{3pt}
\begin{tabular}{lccc}
\toprule
Quantity & Median error & Max. error & Success \\
\midrule
$\norm{I-\tau_fA_P}_2$
& $2.46\times10^{-8}$
& $4.57\times10^{-8}$
& $100\%$ \\
\bottomrule
\end{tabular}
\caption{Relative errors of the matrix-free norm estimator against
exact reduced-grid calculations. Success is the fraction of finite
relative errors at or below $5\%$.}
\label{tab:main_estimator_validation}
\end{table}

\section{Limitations \pencilchange{and Future Directions}}
\label{sec:limitations}

The current implementation uses spatially shared $1\times1$ channel maps and does not capture spatially or frequency-dependent equation coefficients.
Our analysis is local, whereas the deployed solver follows a nonlinear, history-dependent Anderson trajectory~\citep{walker2011anderson,toth2015convergence}. Extending the analysis to the full accelerated dynamics remains future work.
The Canonical realization requires a nonsingular $M$, which is observed but not enforced at the selected checkpoints.
High-accuracy reference solves are substantially more expensive than practical-budget inference and are used only for diagnostics. Our experiments establish prediction gains at finite budgets. They do not isolate a gain at exact equilibria or separate the effects of conditioning and training dynamics.

\pencilchange{An open question is how residual realizations shape Anderson trajectories under finite solver budgets.
A next step is to train Canonical models with an explicit bound on $\kappa_2(M)$.
Shared spatial bases or Fourier-mode groups can introduce spatial or frequency dependence into $S$ and $B$.
The learnable outer update may also extend to finite iterative models such as looped Transformers~\citep{yang2024looped}.}

\section{Conclusion}
\label{sec:conclusion}

\ours learns the outer equilibrium equation while retaining the
backbone architecture and solver. The learned effective coefficients differ from the FNO-DEQ values $(I,0)$. Across all four PDE benchmarks, \ours achieves lower mean test relative $L^2$ error than FNO-DEQ. We also apply the parameterization to an attention-based
DEQ for Airfoil and a multiscale DEQ for image classification.

When \(M\) is nonsingular, the effective coefficients \(M^{-1}S\) and \(M^{-1}B\) determine the equilibrium relation for a given transition \(G_\theta\) and lifted input \(h\). Direct and Canonical share the same roots at fixed weights but can yield different finite-budget predictions. The equilibrium relation and the residual supplied to the solver are thus separate design choices.

\section*{Acknowledgments}
This work was partly supported by Samsung Electronics Co., Ltd(IO250616-13070-01) and Samsung
Research Funding \& Incubation Center for Future Technology of Samsung Electronics under Project
Number SRFC-IT2402-08. Research for this paper was also partly conducted under the
KICT Strategic Research Program(SRP)(project no. 20260437-001, Development of a Construction
Site-Specific Vertical AI Model and Sustainable Platform) funded by the Ministry of Science and
ICT. 

Also, K.L. acknowledges support from the U.S. National Science Foundation under grant IIS 2338909.

The authors used generative AI tools to assist with writing, to improve the clarity, grammar, and readability of the manuscript, to help identify related work, and to assist with coding. The authors reviewed all AI-assisted content and take full responsibility for the final manuscript.

\begingroup
\bibliography{aaai2027}
\endgroup

\clearpage
\appendix

\section{Proofs and Additional Theory}
\label{app:theory}

This appendix provides the complete proofs of the exact-equivalence and
finite-iteration results in the main text, followed by additional local
stability, residual-to-root, correction, and inexact-differentiation bounds.

\subsection{Notation and Model Identities}
\label{app:notation}

For a fixed input $x$, write $h=h(x)$ and $G_\theta(z;h)$ for the input-injected FNO transition. The Direct residual and its residual Jacobian are
\begin{equation}
R_P(z;x)=Mz-SG_\theta(z;h)-Bh,
\end{equation}
\begin{equation}
A_P(z;x)=D_zR_P(z;x)=M-SD_zG_\theta(z;h).
\end{equation}
The matrices are unconstrained spatially shared $1\times1$ channel maps initialized at $M=S=I$ and $B=0$. Active maps are included in the benchmark optimizer and receive the same weight decay as the backbone. Inactive maps in component controls are fixed at their standard values and excluded from the optimizer.

When $M$ is nonsingular,
\begin{align}
R_P(z;x)
&=M\left[z-\bar S G_\theta(z;h)-\bar B h\right],\\
\bar S&=M^{-1}S,
&\bar B&=M^{-1}B.
\label{eq:app_factorization}
\end{align}
The implementation uses differentiable channel-wise solves rather than explicitly forming $M^{-1}$.

\subsection{Approximation-Capacity Inheritance}

\begin{corollary}[Approximation-capacity inheritance]
\label{cor:capacity}
Under the assumptions of the FNO-DEQ universal-approximation result~\citep[Section~6 and Appendix~C]{marwah2023deep}, the Pencil-DEQ model class inherits that result.
\end{corollary}

\begin{proof}
Set $M=S=I$ and $B=0$. The resulting residual is exactly the standard FNO-DEQ residual, so the existing approximation theorem applies.
\end{proof}

\subsection{Exact Left-Equivalence}
\label{app:equivalence_proof}

\begin{theorem}[Nonsingular left-equivalence]
\label{thm:app_left_equiv}
Let $R:\mathbb R^n\times\mathbb R^p\to\mathbb R^n$ be continuously differentiable, and let $C(\eta)$ be continuously differentiable, nonsingular, and independent of $z$. Define $\widetilde R=C(\eta)R$ and $A=D_zR$. Then:
\begin{enumerate}
    \item $R$ and $\widetilde R$ have the same zero set;
    \item if $A$ is nonsingular, $(D_z\widetilde R)^{-1}\widetilde R=A^{-1}R$;
    \item near a common root where $A$ is nonsingular, both residuals define the same locally unique differentiable root branch and root sensitivity;
    \item on that branch, the exact root-mediated gradients of a common differentiable loss are identical; and
    \item the damped residual maps have local Jacobians $I-\tau A$ and $I-\tau CA$.
\end{enumerate}
\end{theorem}

\begin{proof}
Nonsingularity of $C$ gives $CR=0$ if and only if $R=0$. Since $D_z\widetilde R=CA$,
\begin{equation}
(D_z\widetilde R)^{-1}\widetilde R=(CA)^{-1}CR=A^{-1}R.
\end{equation}
At such a root, differentiate the common branch $R(z^\star(\eta),\eta)=0$ given by the implicit function theorem:
\begin{equation}
A D_\eta z^\star+D_\eta R=0.
\end{equation}
For the transformed residual,
\begin{equation}
CA D_\eta z^\star+C D_\eta R+(D_\eta C)R=0.
\end{equation}
The last term vanishes at the root, so the sensitivity is unchanged. Let $v$ solve $A^\top v=\nabla_zL$ and let $\widetilde v$ solve $A^\top C^\top\widetilde v=\nabla_zL$. Then $v=C^\top\widetilde v$. At the root, $D_\eta\widetilde R=C D_\eta R$, so the root-mediated gradient terms coincide. The final statement follows by differentiating the two damped maps.
\end{proof}

\begin{corollary}[Exact-root dependence]
If $M$ is nonsingular, the exact root set depends on $(M,S,B)$ only through $(M^{-1}S,M^{-1}B)$. With the lifting, transition, and decoder fixed, varying $M$ at fixed effective coefficients preserves the prediction at the same root and its exact effective-parameter gradients on a common differentiable root branch. Finite computation can depend on $M$.
\end{corollary}

\begin{remark}[Pure left factors]
For a fixed base residual and a differentiable nonsingular $C_\gamma$, at a root with nonsingular $A$ the partial derivative satisfies
\begin{equation}
\left.D_\gamma(C_\gamma R(z))\right|_{z=z^\star}=(D_\gamma C_\gamma)R(z^\star)=0.
\end{equation}
Thus $D_\gamma z^\star=0$. A pure left factor can still affect truncated training and finite solver trajectories.
\end{remark}

\subsection{Finite Forward and Adjoint Identities}

\begin{theorem}[Local forward recursion and finite-adjoint identity]
\label{thm:app_neumann}
For the residual iteration $z_{k+1}=z_k-\tau R(z_k)$ near a root $z^\star$,
assume $D_zR$ is locally Lipschitz and $\tau>0$ is fixed. Set $A=D_zR(z^\star)$. Then
\begin{equation}
e_{k+1}
=
(I-\tau A)e_k+\mathcal O(\norm{e_k}_2^2),
\qquad
e_k:=z_k-z^\star.
\end{equation}
For nonsingular $A$ and $g\in\mathbb R^n$, define
\begin{equation}
v^\star:=A^{-\top}g,
\qquad
v_K:=\tau\sum_{j=0}^{K-1}(I-\tau A^\top)^jg.
\end{equation}
Then
\begin{equation}
v^\star-v_K
=
(I-\tau A^\top)^Kv^\star.
\end{equation}
Consequently,
\begin{equation}
\norm{v^\star-v_K}_2
\le
\norm{I-\tau A}_2^K\norm{v^\star}_2.
\end{equation}
If $\norm{I-\tau A}_2<1$, the adjoint approximation error decays
geometrically.
\end{theorem}

\begin{proof}
The Lipschitz Jacobian gives the quadratic Taylor remainder. Since
$g=A^\top v^\star$,
\begin{align}
v_K
&=
\sum_{j=0}^{K-1}(I-\tau A^\top)^j
\left[I-(I-\tau A^\top)\right]v^\star\\
&=
\left[I-(I-\tau A^\top)^K\right]v^\star.
\end{align}
Rearranging proves the identity. The norm bound and the conditional
geometric-decay statement follow immediately.
\end{proof}

\begin{corollary}[Effect of a left transformation]
For $\widetilde R=CR$ with nonsingular $C$ independent of $z$, replace $A$ by $CA$ in Theorem~\ref{thm:app_neumann}. Exact root sets agree, and exact root-mediated gradients coincide under Theorem~\ref{thm:app_left_equiv}. The local factor becomes $\norm{I-\tau CA}_2$.
\end{corollary}

The damped phantom-gradient recurrence used by FNO-DEQ has the same local matrix polynomial after linearization~\citep{marwah2023deep,geng2021training}.

\subsection{Local Stability and Residual-to-Root Bounds}

\paragraph{Linear local bounds.}
For a fixed equilibrium, define
\begin{align}
L_P&:=\norm{A_P}_2,
&s_P&:=\sigma_{\min}(A_P),\\
\mu_P&:=\lambda_{\min}\!\left(\frac{A_P+A_P^\top}{2}\right).
\end{align}
When $\mu_P>0$, let $\chi_P:=L_P/\mu_P$.

\begin{theorem}[Conditional forward-backward bound]
\label{thm:conditional_bound}
If $\mu_P>0$, then
\begin{equation}
\norm{I-\tau_fA_P}_2
\le
\sqrt{1-2\tau_f\mu_P+\tau_f^2L_P^2}.
\end{equation}
The right-hand side is minimized at $\tau_f=\mu_P/L_P^2$. Moreover,
\begin{equation}
s_P\ge\mu_P,
\qquad
\kappa_2(A_P)\le\chi_P.
\end{equation}
\end{theorem}

\begin{proof}
Let $H_P:=(A_P+A_P^\top)/2$. For any $e$,
\begin{align}
\norm{(I-\tau_fA_P)e}_2^2
&=\norm e_2^2-2\tau_f e^\top H_Pe+\tau_f^2\norm{A_Pe}_2^2\\
&\le(1-2\tau_f\mu_P+\tau_f^2L_P^2)\norm e_2^2.
\end{align}
The minimizing value follows from the quadratic. Also,
\begin{equation}
\norm{A_Pv}_2\norm v_2\ge v^\top A_Pv=v^\top H_Pv\ge\mu_P\norm v_2^2,
\end{equation}
so $s_P\ge\mu_P$ and $\kappa_2(A_P)\le L_P/\mu_P$.
\end{proof}

\begin{corollary}[SPD relaxation]
If $A_P$ is symmetric positive definite with eigenvalues in $[\mu_P,L_P]$, then the optimal scalar relaxation is
\begin{equation}
\tau_f^\star=\frac{2}{L_P+\mu_P},
\qquad
q^\star=\frac{L_P-\mu_P}{L_P+\mu_P}.
\end{equation}
\end{corollary}

\paragraph{Nonlinear contraction.}
\begin{theorem}[Local nonlinear contraction neighborhood]
Suppose $\norm{A_P(z)-A_P(z^\star)}_2\le\beta_P\norm{z-z^\star}_2$ on $B_r(z^\star)$. Let $q_\star=\norm{I-\tau_fA_P(z^\star)}_2$. If
\begin{equation}
q_\star+\tau_f\beta_Pr<1
\end{equation}
and $T_{\tau_f,P}$ maps the ball into itself, then it has a unique fixed point in the ball and
\begin{equation}
\norm{z_k-z^\star}_2
\le
(q_\star+\tau_f\beta_Pr)^k\norm{z_0-z^\star}_2.
\end{equation}
\end{theorem}

\begin{proof}
For $z\in B_r(z^\star)$,
\begin{equation}
\norm{D_zT_{\tau_f,P}(z)}_2
\le q_\star+\tau_f\norm{A_P(z)-A_P(z^\star)}_2
<1.
\end{equation}
The mean-value integral makes $T_{\tau_f,P}$ a contraction on the invariant ball. Banach's theorem gives the result.
\end{proof}

\paragraph{Residual-to-root bounds.}
\begin{theorem}[Residual-to-equilibrium error]
If $R_P$ is $\mu$-strongly monotone on the segment joining $z$ and $z^\star$, then
\begin{equation}
\norm{z-z^\star}_2\le\frac{\norm{R_P(z;x)}_2}{\mu}.
\end{equation}
If $T_{\tau_f,P}$ is a $q$-contraction on a set containing $z$ and $z^\star$, then
\begin{equation}
\norm{z-z^\star}_2
\le
\frac{\tau_f\norm{R_P(z;x)}_2}{1-q}.
\end{equation}
\end{theorem}

\begin{proof}
Strong monotonicity and Cauchy--Schwarz prove the first bound. For the second,
\begin{align}
\norm{z-z^\star}_2
&\le\norm{z-T(z)}_2+\norm{T(z)-T(z^\star)}_2\\
&\le\tau_f\norm{R_P(z)}_2+q\norm{z-z^\star}_2.
\end{align}
Rearranging gives the result.
\end{proof}

\subsection{Correction Geometry}

\begin{proposition}[Correction invariance]
Let $\delta(z):=A_P(z)^{-1} R_P(z)$ whenever $A_P(z)$ is nonsingular. Under a nonsingular $z$-independent left transformation $\tilde{R} = C R_P$, the correction is unchanged. If $A_P$ is $\beta_P$-Lipschitz on the segment to $z^\star$ and $\sigma_{\min}(A_P(z)) \ge s_P > 0$, then
\begin{equation}
\norm{\delta(z) - (z - z^\star)}_2 \le \frac{\beta_P}{2s_P} \norm{z - z^\star}_2^2.
\end{equation}
\end{proposition}

\begin{proof}
The invariance follows from $(CA_P)^{-1}CR_P=A_P^{-1}R_P$. Let $e=z-z^\star$. Since
\begin{equation}
R_P(z)=\int_0^1A_P(z^\star+te)e\,dt,
\end{equation}
subtracting $e$ from $A_P(z)^{-1}R_P(z)$ and using the Lipschitz and inverse bounds gives the result after integrating $1-t$.
\end{proof}

\subsection{Implicit Differentiation and Adjoint-Error Bounds}

\begin{theorem}[Residual-form implicit differentiation]
Let $\eta$ be a parameter block and suppose $A_P$ is nonsingular. Then
\begin{equation}
D_\eta z^\star=-A_P^{-1}D_\eta R_P.
\end{equation}
For a scalar loss $\mathcal L=L(z^\star,\eta)$ and $A_P^\top v=\nabla_zL$,
\begin{equation}
\nabla_\eta\mathcal L
=
\partial_\eta L-(D_\eta R_P)^\top v.
\end{equation}
For transition parameters,
\begin{equation}
\nabla_\theta\mathcal L
=
\partial_\theta L+(\partial_\theta G_\theta)^\top S^\top v.
\end{equation}
\end{theorem}

\begin{proof}
Differentiate $R_P(z^\star(\eta),\eta)=0$, solve for $D_\eta z^\star$, and substitute into the loss chain rule. Since $D_\theta R_P=-S\partial_\theta G_\theta$, the transition-gradient formula follows.
\end{proof}

\begin{theorem}[Adjoint residual bound]
Let $v^\star$ solve $A_P^\top v^\star=g$, and let $\widetilde v$ have residual
\[
r_b:=g-A_P^\top\widetilde v.
\] If $s_P>0$, then
\begin{equation}
\norm{\widetilde v-v^\star}_2\le\frac{\norm{r_b}_2}{s_P}.
\end{equation}
For transition parameters,
\begin{equation}
\norm{\widetilde\nabla_\theta L-\nabla_\theta L}_2
\le
\frac{\norm{\partial_\theta G_\theta}_2\norm{S}_2}{s_P}\norm{r_b}_2.
\end{equation}
\end{theorem}

\begin{proof}
Since $\widetilde v-v^\star=-A_P^{-\top}r_b$, the adjoint bound follows from $\norm{A_P^{-1}}_2=1/s_P$. Multiplying by $(\partial_\theta G_\theta)^\top S^\top$ gives the parameter-gradient bound.
\end{proof}

\section{Experimental and Evaluation Details}
\label{app:experimental_specification}

\begin{table*}[!t]
\centering
\small
\setlength{\tabcolsep}{3.5pt}
\begin{tabular}{lcccp{3.8cm}}
\toprule
Dataset & Train/Val/Test & Exact source or indices & Resolution & Input $\rightarrow$ output \\
\midrule
Darcy
& $1024/500/524$
& \shortstack{train: \texttt{smooth1[0:1024]}\\
val: \texttt{smooth2[0:500]}\\
test: \texttt{smooth2[500:1024]}}
& $421^2\rightarrow85^2$
& coefficient $a(x)\rightarrow$ solution $u(x)$ \\
NS $\nu=0.01$
& $4500/500/500$
& $0{:}4500\,/\,9500{:}10000\,/\,4501{:}5001$
& $256^2\rightarrow128^2$
& two-channel forcing $\rightarrow$ vorticity \\
NS $\nu=0.001$
& $4500/500/500$
& $0{:}4500\,/\,8788{:}9288\,/\,4501{:}5001$
& $256^2\rightarrow128^2$
& two-channel forcing $\rightarrow$ vorticity \\
Airfoil
& $800/200/200$
& $0{:}800\,/\,800{:}1000\,/\,1000{:}1200$
& $221\times51$
& physical $(X,Y)\rightarrow Q[:,4]$ \\
\bottomrule
\end{tabular}
\caption{Dataset splits, resolutions, and prediction tasks used in the experiments. Validation and test samples are disjoint on every benchmark, keeping model and realization selection independent of test evaluation.}
\label{tab:dataset_details}
\end{table*}

This appendix specifies the datasets, comparison models, training and solver
configuration, validation-only selection rule, evaluation metrics, diagnostic
criteria, implementation environment, and statistical reporting protocol used
throughout the paper.

\subsection{Datasets and Preprocessing}
\label{app:data_details}

Darcy flow and Navier--Stokes use the data distributed with
FNO-DEQ~\citep{marwah2023deep}. The Darcy data originate from the standard
FNO benchmark~\citep{li2021fourier}. Airfoil uses the NACA Euler-flow data
released with Geo-FNO~\citep{li2023fourier}. Table~\ref{tab:dataset_details}
specifies the exact train, validation, and test indices, spatial resolutions,
and prediction tasks.

Each Navier--Stokes file contains five stored frames, and we use the fourth
frame. Darcy is subsampled with stride five and Navier--Stokes with stride two.
Index 4500 is unused in both Navier--Stokes splits. Airfoil uses the original
curvilinear grid, additionally receives computational coordinates
$(\xi_1,\xi_2)$, and pads the latent state by nine points on the right and
bottom. Darcy uses pointwise unit-Gaussian normalization for inputs and
training targets, with predictions and targets decoded before evaluation.
Navier--Stokes and Airfoil use no input or output normalization.

\subsection{Baselines and Control Models}
\label{app:baseline_details}
\label{app:control_implementation}

\begin{table}[!t]
\centering
\small
\begin{tabular}{lc}
\toprule
Benchmark & Repetitions \\
\midrule
Darcy & $32$ \\
NS $\nu=0.01$ & $48$ \\
NS $\nu=0.001$ & $16$ \\
Airfoil & $32$ \\
\bottomrule
\end{tabular}
\caption{Benchmark-specific shared-block repetitions used by FNO-WT. These fixed counts define a finite weight-tied baseline without convergence-based or input-dependent stopping.}
\label{tab:fnowt_steps}
\end{table}

\paragraph{Broad baselines.}
FNO++ is implemented by the explicit input-injected FNO path with one
independently parameterized stacked block at configured depth one. Its block
contains three spectral-plus-pointwise layers, residual propagation, and
repeated lifted-input injection. FNO-WT uses the FNO-DEQ block as a finite
explicit network, repeatedly applying one shared block from a zero latent
state and differentiating through the unrolled computation. It has no
convergence-based stopping criterion. Table~\ref{tab:fnowt_steps} lists the
fixed benchmark-specific repetition counts.

All FNO, FNO++, FNO-WT, and FNO-DEQ results are obtained by retraining under
the benchmark-specific protocol.

\paragraph{Matched controls.}
Adapter-DEQ uses Eq.~\eqref{eq:adapter_transition} with no biases and
zero-initialized $W_2$. For $C=32$, bottleneck width $48$ adds $3{,}072$
parameters. Root-map-only fixes $M=I$ and learns $S$ and $B$. The Diagonal control jointly trains the backbone and $D=\operatorname{diag}(e^\gamma)$. The frozen diagonal check freezes all prediction parameters and trains only $D$. It is used only for the root-invariance experiment.

\begin{table*}[!t]
\centering
\small
\setlength{\tabcolsep}{4pt}
\begin{tabular}{lccc}
\toprule
Setting & Darcy & NS $\nu\in\{0.01,0.001\}$ & Airfoil \\
\midrule
Epochs & $500$ & $500$ & $200$ \\
Batch size & $32$ & $32$ & $16$ \\
Learning rate & $10^{-3}$ & $5\times10^{-3}$ & $10^{-3}$ \\
Weight decay & $10^{-4}$ & $10^{-4}$ & $10^{-4}$ \\
Scheduler & batch-wise cosine & constant & StepLR$(100,0.5)$ \\
Width $C$ & $32$ & $32$ & $32$ \\
Fourier modes & $12\times12$ & $12\times12$ & $16\times16$ \\
Implicit transition & 1 block, 3 spectral layers & same & same \\
Additional MLP & Yes & No & None \\
Gradient clipping & none & none & norm $1.0$ \\
Forward budget $K$ & $32$ & $16$ & $32$ \\
Forward tolerance & $10^{-6}$ & $10^{-3}$ & $10^{-6}$ \\
Phantom damping/steps & $0.5/1$ & $0.8/3$ & $0.8/3$ \\
Initial unrolling & 8 steps/first 300 updates & 12 steps/first 300 updates & 8 steps/first 300 updates \\
\bottomrule
\end{tabular}
\caption{Benchmark-specific optimization, architecture, forward-solver, and phantom-gradient settings. Compared implicit models share these configurations within each benchmark, isolating the effect of the learned outer equation.}
\label{tab:training_protocol}
\end{table*}

\paragraph{Component controls.}
The single-component variants are
\begin{align}
R_M(z;x)&:=Mz-G(z;h),\\
R_S(z;x)&:=z-SG(z;h),\\
R_B(z;x)&:=z-G(z;h)-Bh.
\end{align}
Inactive maps are fixed at their standard values and excluded from the
optimizer. All active added parameters use the same benchmark-level weight
decay as the backbone.

\subsection{Training and Solver Configuration}
\label{app:training_solver}

Table~\ref{tab:training_protocol} lists the benchmark-specific optimization,
architecture, forward-solver, and phantom-gradient settings. Compared implicit
models use these settings unless explicitly stated otherwise.

\paragraph{Common optimization.}
All runs on the four main benchmarks use Adam~\citep{kingma2014adam} with
$(\beta_1,\beta_2)=(0.9,0.999)$, $\epsilon=10^{-8}$, coupled $L^2$ weight
decay, GELU activation~\citep{hendrycks2016gaussian}, and two data-loader
workers. Paired methods share the same backbone initialization within each
seed. Active $M$, $S$, and $B$ maps are optimized jointly with the FNO
backbone and receive the same weight decay as the other active parameters.

\paragraph{Forward solver.}
On the main benchmarks, the implicit models use Anderson acceleration~\citep{anderson1965iterative}
in the forward pass with history size $m=5$, ridge regularization of
$10^{-4}$ in the Anderson KKT system, mixing coefficient $\beta=1$, and zero
initialization. We set $\tau_f=1$ unless otherwise stated. The solver returns the visited iterate with the smallest
monitored residual. The training-time stopping quantity is the batch-level
absolute fixed-point residual $\norm{T(z_k;x)-z_k}_2$. For Direct \ours it
equals $\norm{R_P(z_k;x)}_2$. For Canonical \ours it equals
$\norm{M^{-1}R_P(z_k;x)}_2$.

\begin{table*}[!t]
\centering
\small
\begin{tabular}{llcccc}
\toprule
Dataset & Realization & Seed 0 & Seed 1 & Seed 2 & Mean $\pm$ SD \\
\midrule
Darcy & Direct & 0.0059 & 0.0062 & 0.0056 & $0.0059 \pm 0.0003$ \\
Darcy & Canonical & 0.0056 & 0.0060 & 0.0054 & $0.0057 \pm 0.0003$ \\
NS $\nu=0.01$ & Direct & 0.0954 & 0.0917 & 0.0876 & $0.0916 \pm 0.0039$ \\
NS $\nu=0.01$ & Canonical & 0.0974 & 0.0960 & 0.0950 & $0.0961 \pm 0.0012$ \\
NS $\nu=0.001$ & Direct & 0.1209 & 0.1228 & 0.1205 & $0.1214 \pm 0.0012$ \\
NS $\nu=0.001$ & Canonical & 0.1314 & 0.1307 & 0.1258 & $0.1293 \pm 0.0030$ \\
Airfoil & Direct & 0.0327 & 0.0393 & 0.0310 & $0.0344 \pm 0.0044$ \\
Airfoil & Canonical & 0.0236 & 0.0325 & 0.0258 & $0.0273 \pm 0.0046$ \\
\bottomrule
\end{tabular}
\caption{Validation errors used to select between Direct and Canonical before test evaluation. The validation-only rule selects Canonical for Darcy and Airfoil and Direct for both Navier--Stokes regimes.}
\label{tab:realization_selection_full}
\end{table*}

\paragraph{Backward training.}
Training uses phantom gradients rather than the configured backward Anderson
solver. The benchmark-specific damping and number of phantom steps are listed
in Table~\ref{tab:training_protocol}.

\subsection{Validation-Only Model Selection}
\label{app:realization_selection}

For realization $r\in\mathcal R$ and seed $s\in\{0,1,2\}$, where
\[
\mathcal R:=\{\mathrm{Direct},\mathrm{Canonical}\},
\]
we first select the validation-best checkpoint
\begin{equation}
t_{s,r}^{\star}
:=\arg\min_t L_{\mathrm{val}}^2(\theta_{s,r,t}),
\qquad
V_{s,r}:=L_{\mathrm{val}}^2(\theta_{s,r,t_{s,r}^{\star}}).
\end{equation}
We then select one realization per benchmark using
\begin{equation}
r^{\star}
:=\arg\min_{r\in\mathcal R}\frac{1}{3}\sum_{s=0}^{2}V_{s,r}.
\label{eq:realization_selection_rule}
\end{equation}
The selected realization is shared by all three reported seeds. Test
evaluation follows only after both the checkpoint and benchmark-level
realization are fixed, and all post-training diagnostics reuse these fixed
checkpoints. Table~\ref{tab:realization_selection_full} reports the seed-level
validation errors and resulting choices.

\begin{table*}[!t]
\centering
\small
\setlength{\tabcolsep}{3.5pt}
\begin{tabular}{lcccccc}
\toprule
Model
& \shortstack{Added\\parameters}
& Parameters
& Overhead
& \shortstack{Time\\(ms/sample)}
& \shortstack{Train peak\\MB}
& \shortstack{Infer. peak\\MB} \\
\midrule
FNO-DEQ
& $0$
& $1{,}188{,}385$
& $0.000\%$
& $10.944$
& $2567.63$
& $2458.93$ \\
Adapter-DEQ
& $3C^2$
& $1{,}191{,}457$
& $0.259\%$
& $12.369$
& $3435.08$
& $2458.94$ \\
Root-map-only
& $2C^2$
& $1{,}190{,}433$
& $0.172\%$
& $12.049$
& $2848.30$
& $2606.94$ \\
Diagonal
& $C$
& $1{,}188{,}417$
& $0.003\%$
& $11.549$
& $2849.41$
& $2606.95$ \\
\ours
& $3C^2$
& $1{,}191{,}457$
& $0.259\%$
& $12.497$
& $3070.03$
& $2606.94$ \\
\bottomrule
\end{tabular}
\caption{Parameter, runtime, and memory costs of the matched controls on Navier--Stokes $\nu=0.01$. Adapter-DEQ and \ours have identical parameter overhead but different computational profiles, showing that parameter matching does not imply matched execution cost.}
\label{tab:control_cost}
\end{table*}

\subsection{Metrics, Reference Criteria, and Diagnostics}
\label{app:reference_protocol}

\paragraph{Prediction metrics.}
For a prediction $\widehat y$ and target $y$,
\begin{equation}
\ell_2(\widehat y,y):=\frac{\norm{\widehat y-y}_2}{\norm y_2+\varepsilon}.
\end{equation}
Relative gain over FNO-DEQ is
\begin{equation}
\operatorname{Gain}(\%)
:=100\frac{E_{\mathrm{FNO\text{-}DEQ}}-E_{\mathrm{Pencil}}}
{E_{\mathrm{FNO\text{-}DEQ}}}.
\end{equation}
We denote the forward budget by $K$ and the actual number of function evaluations by NFE. On $N_d$ validation samples, the mean error at budget $K$ is
\begin{equation}
E_K:=\frac{1}{N_d}\sum_{i=1}^{N_d}
\ell_2(\widehat y(z_{K,i}),y_i).
\end{equation}

\paragraph{Strict forward-reference criterion.}
A state is used as an equilibrium reference only when the declared reference
criterion is satisfied. A terminal state from a failed reference solve is
retained as capped telemetry and is not used as $z_{\rm ref}$ or
$E_{\rm ref}$. The strict residual-realization audit uses float64, zero
initialization, Anderson acceleration, a maximum of $512$ function
evaluations, and tolerance $10^{-10}$. For Canonical \ours, the stopping
quantity is
\begin{equation}
\widehat r_{\mathrm{can}}(z):=
\frac{\norm{z-M^{-1}(SG_\theta(z;h)+Bh)}_2}
{\norm z_2+\norm{M^{-1}(SG_\theta(z;h)+Bh)}_2}.
\end{equation}
The Direct quantity is defined analogously using its native residual. A run
that reaches $512$ NFE without meeting the tolerance is a capped reference
failure.

\paragraph{Same-checkpoint distances.}
For a validated root $z_{\rm ref}$,
\begin{equation}
d_{\rm eq}(z_K):=
\frac{\norm{z_K-z_{\rm ref}}_2}{\norm{z_{\rm ref}}_2+\varepsilon},
\end{equation}
\begin{equation}
d_{\rm pred}(z_K):=
\frac{\norm{\widehat y(z_K)-\widehat y(z_{\rm ref})}_2}
{\norm{\widehat y(z_{\rm ref})}_2+\varepsilon}.
\end{equation}
In the same-checkpoint intervention, the common-reference set consists of the
$133$ pairs with a validated Direct root. Prediction error $E_K$ is computed
on all $150$ pairs. Successful reference NFE is conditioned on convergence.
Capped reference NFE assigns $512$ to failed runs before averaging within each
seed.

\paragraph{Backward diagnostics.}
The high-accuracy reference adjoint system is solved with
GMRES~\citep{saad1986gmres}, a maximum of $128$ iterations, and tolerance
$10^{-10}$. The finite recurrence uses the same damping as the
phantom-gradient implementation.

\paragraph{Matrix-free estimator diagnostics.}
Matrix-free products use
\begin{equation}
A_Pv=Mv-S(J_Gv),
\qquad
A_P^\top v=M^\top v-J_G^\top(S^\top v),
\end{equation}
implemented with JVP and VJP operations. Reduced-grid checks materialize the
full Jacobian for exact SVD or eigendecomposition. Estimator success rates are
reported together with estimation errors.

\subsection{Implementation, Timing, and Statistical Reporting}
\label{app:compute_environment}

\paragraph{Software and hardware.}
All models were implemented in Python~3.10.19 using PyTorch~2.10.0~\citep{paszke2019pytorch} and CUDA~12.8. Training and standard evaluation
were performed on NVIDIA RTX A6000 GPUs with 48\,GB of memory. Each training
run used a single GPU, and the three seeds were run independently. Unless
stated otherwise, training and evaluation used float32 precision. Strict
reference solves and reduced-grid Jacobian audits used float64 precision.

\paragraph{Timing and memory.}
Trainable parameters are counted as the sum of \texttt{numel(p)} over
parameters with \texttt{requires\_grad=True}. Timing includes the nonlinear
map, Anderson least-squares operations, stopping checks, and additional
residual evaluations. Memory is peak allocated GPU memory after reset and
synchronization. Compared models share precision, batch size, resolution,
warm-up, and repetition count within each timing protocol.
We report separate measurements for the fixed-budget comparison
(Tables~\ref{tab:main_cost} and~\ref{tab:control_cost}), the forward-budget sweep
(Table~\ref{tab:solver_budget_sweep}), and the component study
(Table~\ref{tab:component_time_all}). Timings at the same $K$ can therefore
differ across tables. We compute each overhead using the FNO-DEQ time
from the corresponding comparison.

\paragraph{Statistical reporting.}
The main predictive tables report the mean and sample standard deviation of three
seed-level errors. Focused diagnostics use validation samples paired by seed
and sample index. Reference success rates and NFE statistics are first
computed within seed and then summarized by their mean and sample standard
deviation across the three seeds. Paired bootstrap intervals, when reported,
resample examples within seed and average the paired seed-level difference.

\section{Additional Results and Diagnostics}
\label{app:extended_results}

The subsections below follow the order of the main empirical results: cost,
forward-budget behavior, learned effective coefficients, exact-root and
finite-realization effects, backward approximation, and estimator validation.
The remaining subsections report complete component-timing values, the estimator audit, and an auxiliary input-noise sensitivity check.

\begin{table*}[!t]
\centering
\small
\setlength{\tabcolsep}{5pt}
\begin{tabular}{rcccc}
\toprule
$K$
& FNO-DEQ test $L^2$
& \ours test $L^2$
& Gain
& Time (ms/sample), FNO-DEQ / \ours \\
\midrule
$4$
& $\mathbf{0.7329 \pm 0.0265}$
& $0.7392 \pm 0.0448$
& $-0.86\%$
& $2.39/2.82$ \\
$8$
& $0.5217 \pm 0.0279$
& $\mathbf{0.3834 \pm 0.1176}$
& $+26.53\%$
& $4.98/5.81$ \\
$16$
& $0.1024 \pm 0.0081$
& $\mathbf{0.0953 \pm 0.0028}$
& $+7.01\%$
& $10.28/11.89$ \\
$24$
& $0.0868 \pm 0.0087$
& $\mathbf{0.0810 \pm 0.0005}$
& $+6.59\%$
& $15.57/17.98$ \\
$48$
& $0.0864 \pm 0.0089$
& $\mathbf{0.0806 \pm 0.0005}$
& $+6.68\%$
& $31.47/36.23$ \\
$64$
& $0.0864 \pm 0.0088$
& $\mathbf{0.0806 \pm 0.0005}$
& $+6.66\%$
& $42.11/48.33$ \\
\bottomrule
\end{tabular}
\caption{Test relative $L^2$ error and synchronized inference time on Navier--Stokes ($\nu=0.01$). This sweep measures time separately from the fixed-budget comparison in Table~\ref{tab:main_cost}.}
\label{tab:solver_budget_sweep}
\end{table*}

\begin{table*}[!t]
\centering
\small
\setlength{\tabcolsep}{3.5pt}
\begin{tabular}{lllcccc}
\toprule
Dataset
& Realization
& Seed
& $\sigma_{\min}(M)$
& $\kappa_2(M)$
& $\norm{M^{-1}S-I}_F$
& $\norm{M^{-1}B}_F$ \\
\midrule
Darcy
& Canonical
& 0
& 0.511
& 2.599
& 2.926
& 0.493 \\
&
&
1
& 0.564
& 2.481
& 2.542
& 0.574 \\
&
&
2
& 0.541
& 2.495
& 2.897
& 0.651 \\
&
&
Mean $\pm$ SD
& $0.539 \pm 0.026$
& $2.525 \pm 0.064$
& $2.789 \pm 0.214$
& $0.573 \pm 0.079$ \\
\midrule
NS $\nu=0.01$
& Direct
& 0
& 0.316
& 9.332
& 14.334
& 5.413 \\
&
&
1
& 0.276
& 10.741
& 12.809
& 4.557 \\
&
&
2
& 0.294
& 9.888
& 13.394
& 4.490 \\
&
&
Mean $\pm$ SD
& $0.296 \pm 0.020$
& $9.987 \pm 0.710$
& $13.513 \pm 0.769$
& $4.820 \pm 0.515$ \\
\midrule
NS $\nu=0.001$
& Direct
& 0
& 0.296
& 9.809
& 18.850
& 4.511 \\
&
&
1
& 0.302
& 9.488
& 21.280
& 7.345 \\
&
&
2
& 0.356
& 8.208
& 15.921
& 7.664 \\
&
&
Mean $\pm$ SD
& $0.318 \pm 0.033$
& $9.168 \pm 0.847$
& $18.684 \pm 2.683$
& $6.507 \pm 1.736$ \\
\midrule
Airfoil
& Canonical
& 0
& 0.292
& 5.889
& 8.006
& 4.130 \\
&
&
1
& 0.226
& 7.123
& 7.357
& 3.257 \\
&
&
2
& 0.243
& 6.544
& 7.743
& 1.874 \\
&
&
Mean $\pm$ SD
& $0.254 \pm 0.034$
& $6.519 \pm 0.617$
& $7.702 \pm 0.326$
& $3.087 \pm 1.138$ \\
\bottomrule
\end{tabular}
\caption{Conditioning and effective-coefficient statistics at the selected \ours checkpoints. All learned $M$ matrices are numerically nonsingular, and every benchmark learns nonidentity transition coefficients and nonzero direct-input coefficients.}
\label{tab:operator_telemetry}
\end{table*}

\subsection{Capacity and Cost}
\label{app:cost_results}

Table~\ref{tab:control_cost} reports parameter count, synchronized inference
time, and peak GPU memory for FNO-DEQ and the matched controls on
Navier--Stokes $\nu=0.01$. All measurements use the same precision, batch
size, resolution, warm-up, and repetition count.

\subsection{Forward Solver Budget Results}
\label{app:solver_budget_full}

The validation-selected checkpoints are held fixed, and only the number of
forward solver steps is varied over $K\in\{4,8,16,24,48,64\}$.
Table~\ref{tab:solver_budget_sweep} reports the numerical values underlying
Figure~\ref{fig:l2_error_per_time}.

\subsection{Learned Effective Coefficients}
\label{app:operator_telemetry}

Table~\ref{tab:operator_telemetry} reports the conditioning of $M$ and the effective coefficients at the checkpoints selected for Table~\ref{tab:main_results}. All selected $M$ matrices are numerically nonsingular. We compute $M^{-1}S$ and $M^{-1}B$ by solving channel-wise linear systems. For Navier--Stokes, these values serve only as diagnostics because Direct inference does not solve a system with $M$. Appendix~\ref{app:airfoil_dec2_solver_audit} uses separately trained Airfoil checkpoints.

\subsection{Exact Roots and Finite Residual Realizations}
\label{app:reference_results}
\label{app:frozen_root_invariance}

\paragraph{Frozen-Diagonal root invariance.}
For each FNO-DEQ seed checkpoint, all lifting, backbone, decoder, and
prediction parameters are frozen, and only the nonsingular diagonal factor
$D=\operatorname{diag}(e^\gamma)$ is optimized. The base and transformed
residuals are then solved from the same initialization under the same
high-accuracy protocol. Table~\ref{tab:root_invariance_main} reports the
resulting state, prediction, and relative-$L^2$-error differences.

\begin{table}[!t]
\centering
\small
\begin{tabular}{lcc}
\toprule
Metric & Direct & Canonical \\
\midrule
$E_{16}$
& $\mathbf{0.0895 \pm 0.0019}$
& $0.1764 \pm 0.0533$ \\
$E_{24}$
& $\mathbf{0.0733 \pm 0.0037}$
& $0.1585 \pm 0.0532$ \\
$E_{48}$
& $\mathbf{0.0734 \pm 0.0044}$
& $0.1635 \pm 0.0725$ \\
\bottomrule
\end{tabular}
\caption{Same-checkpoint comparison of Direct and Canonical finite forward trajectories. Direct has substantially lower error at $K\in\{16,24,48\}$ despite the two realizations having identical exact zero sets.}
\label{tab:realization_intervention}
\end{table}

\begin{table*}[!t]
\centering
\small
\setlength{\tabcolsep}{3.5pt}
\begin{tabular}{lcccccc}
\toprule
Realization
& Seed
& Success
& \shortstack{Cap\\failures}
& \shortstack{Early\\failures}
& \shortstack{Successful\\NFE}
& \shortstack{Capped\\NFE} \\
\midrule
Direct
& $0$
& $40/50$
& $10$
& $0$
& $315.45$
& $354.76$ \\
Direct
& $1$
& $50/50$
& $0$
& $0$
& $296.34$
& $296.34$ \\
Direct
& $2$
& $43/50$
& $7$
& $0$
& $390.12$
& $407.18$ \\
Direct
& Mean $\pm$ SD
& $88.7\% \pm 10.3\%$
& $5.7 \pm 5.1$
& $0$
& $334.0 \pm 49.6$
& $352.8 \pm 55.4$ \\
\midrule
Canonical
& $0$
& $0/50$
& $50$
& $0$
& \NA
& $512$ \\
Canonical
& $1$
& $0/50$
& $50$
& $0$
& \NA
& $512$ \\
Canonical
& $2$
& $0/50$
& $50$
& $0$
& \NA
& $512$ \\
Canonical
& Mean $\pm$ SD
& $0.0\% \pm 0.0\%$
& $50.0 \pm 0.0$
& $0$
& \NA
& $512$ \\
\bottomrule
\end{tabular}
\caption{Strict forward-reference convergence for the same Direct and Canonical checkpoints. Direct satisfies the criterion on $133$ of $150$ pairs, whereas all Canonical runs reach the $512$-NFE cap without an early numerical failure.}
\label{tab:strict_reference}
\end{table*}

\paragraph{Same-checkpoint finite-budget errors.}
We evaluate Direct and Canonical using the same trained \ours parameters,
zero initialization, validation samples, and Anderson settings. The two
realizations have the same algebraic zero set because the evaluated $M$
matrices are nonsingular. Only the residual presented to Anderson acceleration
is changed. Table~\ref{tab:realization_intervention} reports prediction
errors at $K\in\{16,24,48\}$ for the comparison summarized in
Figure~\ref{fig:direct_vs_left_model}.

\paragraph{Strict forward-reference results.}
The strict calculation follows the float64, zero-initialized, $512$-NFE,
$10^{-10}$ protocol in Appendix~\ref{app:reference_protocol}.
Table~\ref{tab:strict_reference} reports seed-level convergence and NFE
statistics. Direct satisfies the criterion on $133$ of $150$
sample-checkpoint pairs, whereas all Canonical runs reach the NFE cap.

At $512$ NFE, the Canonical native residual has minimum
$4.52\times10^{-5}$, median $0.1634$, mean $0.1599$, and maximum $0.4975$.
These are capped runs rather than early numerical failures, and their terminal
states are not used as equilibrium references.

\begin{table*}[!t]
\centering
\small
\setlength{\tabcolsep}{4pt}
\begin{tabular}{rcccc}
\toprule
$K_{\rm bwd}$
& \multicolumn{2}{c}{FNO-DEQ}
& \multicolumn{2}{c}{\ours} \\
\cmidrule(lr){2-3}\cmidrule(lr){4-5}
& Adjoint error & Gradient error
& Adjoint error & Gradient error \\
\midrule
$3$
& $\mathbf{0.6491 \pm 0.0205}$
& $\mathbf{0.5038 \pm 0.0211}$
& $0.6944 \pm 0.0464$
& $0.6233 \pm 0.0693$ \\
$8$
& $\mathbf{0.3148 \pm 0.0505}$
& $\mathbf{0.2306 \pm 0.0534}$
& $0.3722 \pm 0.0461$
& $0.3974 \pm 0.0919$ \\
$16$
& $0.6916 \pm 0.7723$
& $1.2104 \pm 1.8443$
& $\mathbf{0.5226 \pm 0.2043}$
& $\mathbf{0.8455 \pm 0.3778}$ \\
$24$
& $31.20 \pm 40.84$
& $61.28 \pm 100.13$
& $2.303 \pm 1.742$
& $4.246 \pm 3.264$ \\
$48$
& $(5.843 \pm 6.322)\times10^6$
& $(1.023 \pm 1.603)\times10^7$
& $(1.109 \pm 1.411)\times10^3$
& $(2.425 \pm 3.124)\times10^3$ \\
\bottomrule
\end{tabular}
\caption{Phantom-gradient approximation errors across backward budgets. FNO-DEQ is more accurate at $K_{\rm bwd}\in\{3,8\}$, but \ours becomes more accurate at $K_{\rm bwd}=16$ and exhibits a much smaller error increase at larger budgets.}
\label{tab:full_phantom_sweep}
\end{table*}

\subsection{Backward Approximation}
\label{app:backward_results}

\begin{table}[!t]
\centering
\small
\setlength{\tabcolsep}{6pt}
\begin{tabular}{@{}lcc@{}}
\toprule
Model
& Adjoint ref.\ success
& Successful adjoint ref.\ NFE \\
\midrule
FNO-DEQ
& 100\%
& $118.13 \pm 7.50$ \\
Pencil-DEQ
& 100\%
& $116.37 \pm 4.72$ \\
\bottomrule
\end{tabular}
\caption{High-accuracy adjoint-reference results on
Navier--Stokes $\nu=0.01$. The reference adjoint solve
succeeds for every evaluated sample under both models.}
\label{tab:adjoint_reference}
\end{table}

\paragraph{High-accuracy adjoint reference solves.}
Table~\ref{tab:adjoint_reference} reports the success rates
and successful-solve NFE of the high-accuracy adjoint
references. The adjoint reference solve succeeds on every
evaluated sample for both models.

\paragraph{Full phantom-gradient sweep.}
Table~\ref{tab:full_phantom_sweep} reports the complete sweep over $K_{\rm bwd}\in\{3,8,16,24,48\}$.
FNO-DEQ is more accurate at $K_{\rm bwd}\in\{3,8\}$, whereas \ours becomes more accurate from $K_{\rm bwd}=16$ onward and shows a smaller error increase at larger budgets. Each entry summarizes errors over the same $50$ fixed validation samples per seed.

\begin{table}[!t]
\centering
\small
\begin{tabular}{rcc}
\toprule
$K_{\rm bwd}$ & FNO-DEQ & \ours \\
\midrule
$4$  & $\mathbf{0.6365}$ & $0.6707$ \\
$8$  & $\mathbf{0.3326}$ & $0.3690$ \\
$16$ & $0.1248$ & $\mathbf{0.0997}$ \\
$24$ & $0.0686$ & $\mathbf{0.0263}$ \\
$48$ & $0.0236$ & $\mathbf{0.0006}$ \\
\bottomrule
\end{tabular}
\caption{Stored-state adjoint errors under a separate $20$-sample-per-seed protocol. Errors decrease with backward budget for both models, with \ours becoming lower from $K_{\rm bwd}=16$ onward.}
\label{tab:backward_sweep_n20}
\end{table}

\begin{table*}[!t]
\centering
\small
\setlength{\tabcolsep}{5pt}
\begin{tabular}{llccc}
\toprule
Dataset & Model & Seeds (0/1/2) & Mean $\pm$ SD & Overhead \\
\midrule
NS $\nu=0.01$
& FNO-DEQ
& 10.286 / 10.294 / 10.289
& $10.290 \pm 0.004$
& $0\%$ \\
& $M$-only
& 11.465 / 11.442 / 11.484
& $11.464 \pm 0.021$
& $+11.4\%$ \\
& $S$-only
& 11.472 / 11.488 / 11.489
& $11.483 \pm 0.010$
& $+11.6\%$ \\
& $B$-only
& 11.004 / 11.013 / 10.994
& $11.004 \pm 0.010$
& $+6.9\%$ \\
& \ours
& 11.909 / 11.924 / 11.920
& $11.918 \pm 0.008$
& $+15.8\%$ \\
\midrule
NS $\nu=0.001$
& FNO-DEQ
& 10.314 / 10.294 / 10.284
& $10.297 \pm 0.015$
& $0\%$ \\
& $M$-only
& 11.486 / 11.490 / 11.486
& $11.487 \pm 0.002$
& $+11.6\%$ \\
& $S$-only
& 11.482 / 11.492 / 11.502
& $11.492 \pm 0.010$
& $+11.6\%$ \\
& $B$-only
& 10.981 / 11.012 / 10.963
& $10.985 \pm 0.025$
& $+6.7\%$ \\
& \ours
& 11.930 / 11.925 / 11.936
& $11.930 \pm 0.006$
& $+15.9\%$ \\
\midrule
Airfoil
& FNO-DEQ
& 14.956 / 14.951 / 14.994
& $14.967 \pm 0.024$
& $0\%$ \\
& $M$-only
& 16.744 / 16.741 / 16.703
& $16.729 \pm 0.023$
& $+11.8\%$ \\
& $S$-only
& 16.683 / 16.724 / 16.750
& $16.719 \pm 0.034$
& $+11.7\%$ \\
& $B$-only
& 16.022 / 16.015 / 15.988
& $16.008 \pm 0.018$
& $+7.0\%$ \\
& \ours
& 17.387 / 17.381 / 17.354
& $17.374 \pm 0.018$
& $+16.1\%$ \\
\bottomrule
\end{tabular}
\caption{Inference times (ms/sample) and overheads for the single-component and full outer equations. $B$-only is consistently the least expensive modification, whereas \ours incurs approximately $16\%$ overhead by evaluating all three learned operators.}
\label{tab:component_time_all}
\end{table*}

\paragraph{Stored-state adjoint sweep.}
Table~\ref{tab:backward_sweep_n20} reports a separate diagnostic using $20$
samples per seed at stored forward states. This protocol is distinct from the
$50$-sample phantom-gradient sweep above and is reported separately rather
than combined numerically with it.

\subsection{Complete Component Timing Values}
\label{app:additional_components}

Table~\ref{tab:component_time_all} reports the seed-level inference times used in Section~\ref{sec:control_results}. Each overhead is relative to the FNO-DEQ mean measured in the same component study.

\subsection{Estimator Audit}
\label{app:estimator_audit}

\begin{table}[!t]
\centering
\small
\setlength{\tabcolsep}{4pt}
\begin{tabular}{lccc}
\toprule
Quantity & Median relative error & Maximum & Success \\
\midrule
$\sigma_{\min}(A)$ & $1.72\times10^{-5}$ & $0.420$ & $93.3\%$ \\
$\kappa_2(A)$ & $1.72\times10^{-5}$ & $0.296$ & $93.3\%$ \\
$\norm{I-\tau A}_2$ & $2.46\times10^{-8}$ & $4.57\times10^{-8}$ & $100\%$ \\
\bottomrule
\end{tabular}
\caption{Reduced-grid comparison of matrix-free estimates with exact calculations. The amplification-norm estimator succeeds in every case with approximately $10^{-8}$ relative error, whereas the estimators of $\sigma_{\min}(A)$ and $\kappa_2(A)$ are less reliable.}
\label{tab:estimator_audit}
\end{table}

At reduced spatial resolution, the full Jacobian can be materialized and the
matrix-free estimates can be compared with exact singular-value calculations.
Table~\ref{tab:estimator_audit} reports the complete reduced-grid audit.
For the amplification norm, success is the fraction of finite relative errors at or below $5\%$ (Table~\ref{tab:main_estimator_validation}).

At full resolution,
\begin{align}
\norm{I-A}_2&=11.883 \pm 1.506
&&\text{for FNO-DEQ},\\
\norm{I-A}_2&=10.700 \pm 1.492
&&\text{for \ours}.
\end{align}
Both values exceed one at $\tau_f=1$ and therefore do not certify contraction
of the unaccelerated residual map. These values are used only as local
one-step measurements. The finite Anderson trajectories are measured directly
in Sections~\ref{sec:solver_budget_results} and
\ref{sec:finite_computation_results}.

\subsection{Additional Input-Noise Sensitivity Check}
\label{app:noise_robustness}

\begin{table}[!t]
\centering
\small
\setlength{\tabcolsep}{4pt}
\begin{tabular}{lcc}
\toprule
Model & $\sigma$ & Rel. $L^2$ \\
\midrule
FNO
& $0$
& $0.2622 \pm 0.0657$ \\
& $0.005$
& $0.2623 \pm 0.0656$ \\
& $0.01$
& $0.2623 \pm 0.0655$ \\
& $0.02$
& $0.2627 \pm 0.0650$ \\
\midrule
FNO-DEQ
& $0$
& $0.1024 \pm 0.0081$ \\
& $0.005$
& $0.1024 \pm 0.0081$ \\
& $0.01$
& $0.1024 \pm 0.0081$ \\
& $0.02$
& $0.1025 \pm 0.0080$ \\
\midrule
\ours
& $0$
& $\mathbf{0.0953 \pm 0.0028}$ \\
& $0.005$
& $\mathbf{0.0953 \pm 0.0028}$ \\
& $0.01$
& $\mathbf{0.0953 \pm 0.0028}$ \\
& $0.02$
& $\mathbf{0.0954 \pm 0.0028}$ \\
\bottomrule
\end{tabular}
\caption{Input-noise sensitivity on Navier--Stokes
$\nu=0.01$. All models are nearly insensitive over the tested
range, while \ours maintains the lowest error.}
\label{tab:noise_robustness}
\end{table}

We perturb Navier--Stokes inputs at test time using
$\widetilde x:=x+\sigma s_x\epsilon$ with
$\sigma\in\{0,0.005,0.01,0.02\}$. Each checkpoint is evaluated with three
noise draws, which are averaged within seed before the three-seed summary.
Table~\ref{tab:noise_robustness} reports absolute relative $L^2$ error. Although no distinct robustness improvement is observed, \ours maintains its accuracy advantage under input perturbations.

\begingroup
\pencilchangecolor
\section{\pencilchange{Additional Comparisons and Diagnostics}}
\label{app:additional_comparisons}

\begin{table*}[!t]
\pencilchangecolor
\centering
\small
\begin{tabular}{lcccc}
\toprule
Seed & NS ($\nu=0.01$) & NS ($\nu=0.001$) & Darcy & Airfoil \\
\midrule
0 & $0.111351/0.096987$ & $0.139782/0.131056$ & $0.005742/0.005699$ & $0.030806/0.025815$ \\
1 & $0.100417/0.092005$ & $0.136873/0.134146$ & $0.005898/0.006068$ & $0.034463/0.026302$ \\
2 & $0.095523/0.096766$ & $0.128526/0.130060$ & $0.005771/0.005444$ & $0.032417/0.022027$ \\
3 & $0.106556/0.092313$ & $0.146384/0.127097$ & $0.005963/0.005746$ & $0.030170/0.025450$ \\
4 & $0.104619/0.093272$ & $0.134688/0.127889$ & $0.005807/0.005661$ & $0.033310/0.024166$ \\
\bottomrule
\end{tabular}
\caption{\pencilchange{Test relative $L^2$ by seed in the follow-up runs. Each cell reports FNO-DEQ/\ours.}}
\label{tab:followup_seed_pairs}
\end{table*}

\begin{table*}[!t]
\pencilchangecolor
\centering
\small
\begin{tabular}{lccccc}
\toprule
Benchmark & FNO-DEQ & \ours & Error reduction & \ours wins & Paired 95\% CI \\
\midrule
NS ($\nu=0.01$) & $0.103693\pm0.006025$ & $0.094269\pm0.002427$ & 9.1\% & 4/5 & $[0.001422,\,0.017427]$ \\
NS ($\nu=0.001$) & $0.137250\pm0.006570$ & $0.130049\pm0.002792$ & 5.2\% & 4/5 & $[-0.002514,\,0.016916]$ \\
Darcy & $0.005836\pm0.000092$ & $0.005724\pm0.000225$ & 1.9\% & 4/5 & $[-0.000122,\,0.000347]$ \\
Airfoil & $0.032233\pm0.001765$ & $0.024752\pm0.001717$ & 23.2\% & 5/5 & $[0.004345,\,0.010617]$ \\
\bottomrule
\end{tabular}
\caption{\pencilchange{Five-seed follow-up test relative $L^2$ (mean $\pm$ sample SD). Differences are FNO-DEQ minus \ours. Reductions are calculated before rounding.}}
\label{tab:followup_five_seed_summary}
\end{table*}

\paragraph{\pencilchange{The learnable outer equation.}}
The state-side map $M$, transition-side map $S$, and input-side map $B$
set how the hidden state, nonlinear transition, and lifted input enter
the equilibrium relation. We train them jointly with $G_\theta$ under
a fixed Anderson solver. This complements learned equilibrium
solvers such as \citet{bai2021neural}, which learn initialization and
updates for a given DEQ. The effective coefficients in
Eq.~\eqref{eq:effective_coefficients} specify an exact relation within the
generic DEQ formulation. Retaining $M,S,B$ specifies the residual factorization
used in finite computation (Section~\ref{sec:effective_coefficients}).

\subsection{\pencilchange{Five-Seed Predictive Accuracy}}
\label{app:five_seed_accuracy}

\begin{table*}[!t]
\pencilchangecolor
\centering
\small
\begin{tabular}{lcccc}
\toprule
Method & Test relative $L^2$ & Error reduction with Full & Full wins & Paired 95\% CI \\
\midrule
FNO-DEQ & $0.032233\pm0.001765$ & 23.2\% & 5/5 & $[0.004345,\,0.010617]$ \\
Adapter-DEQ & $0.032146\pm0.002616$ & 23.0\% & 5/5 & $[0.004558,\,0.010230]$ \\
B-only & $0.030914\pm0.002428$ & 19.9\% & 5/5 & $[0.002464,\,0.009859]$ \\
$M+B$ & $0.030119\pm0.002669$ & 17.8\% & 5/5 & $[0.001995,\,0.008738]$ \\
Root-map-only & $0.030956\pm0.002667$ & 20.0\% & 5/5 & $[0.002295,\,0.010113]$ \\
Full Canonical & $0.024752\pm0.001717$ & -- & -- & -- \\
\bottomrule
\end{tabular}
\caption{\pencilchange{Airfoil structural comparisons over five seeds. Paired differences are comparator minus Full Canonical and intervals are exploratory and unadjusted.}}
\label{tab:followup_airfoil_controls}
\end{table*}

We report follow-up runs for training seeds $0$ through $4$ separately from
the three-seed results in Table~\ref{tab:main_results}. The reported
\ours realization is Direct for both Navier--Stokes settings and Canonical
for Darcy and Airfoil. Table~\ref{tab:followup_seed_pairs} gives the test
relative $L^2$ errors for each seed, and
Table~\ref{tab:followup_five_seed_summary} summarizes the paired comparisons.
Each pair consists of the two runs with the same seed. For the difference
$d_s=E_{\mathrm{FNO\text{-}DEQ},s}-E_{\mathrm{Pencil},s}$, we report the
unadjusted paired-$t$ interval $\bar d\pm t_{0.975,4}s_d/\sqrt{5}$, where
$s_d$ is the sample standard deviation across seed pairs. These exploratory intervals lie above zero for NS ($\nu=0.01$) and Airfoil and include zero for NS ($\nu=0.001$) and Darcy.
In the original three-seed comparison, the strongest competing baselines
on Airfoil and Darcy are FNO++ and FNO-WT, respectively. Relative to these
baselines, \ours has approximately $10.7\%$ lower mean error on Airfoil
and $1.4\%$ higher mean error on Darcy (Table~\ref{tab:main_results}).

\subsection{\pencilchange{Airfoil Structural Controls}}
\label{app:airfoil_structural_followup}

We compare Full Canonical with B-only, $M+B$ (which fixes $S=I$),
Root-map-only (which fixes $M=I$), and Adapter-DEQ using five training seeds
on Airfoil. Adapter-DEQ places the same number of additional parameters
inside the transition, as in Section~\ref{sec:controls}. Root-map-only
learns the effective coefficients in Eq.~\eqref{eq:effective_coefficients}
directly and serves as a control within the same exact relation class.
Full has lower test error in all five seed pairs against each control.
Its mean reductions relative to B-only, $M+B$, and Root-map-only are
$19.9\%$, $17.8\%$, and $20.0\%$, respectively
(Table~\ref{tab:followup_airfoil_controls}).

In a separate comparison that matches the regularization of Full and
Root-map-only, test relative $L^2$ is $0.02506\pm0.00255$ versus
$0.03208\pm0.00032$ on Airfoil (three seeds), and $0.09701\pm0.00169$
versus $0.10754\pm0.01077$ on NS ($\nu=0.01$, five seeds), in Full/Root order.
The reductions in mean error are $21.9\%$ and $9.8\%$. These comparisons
evaluate separately trained models. The fixed-checkpoint experiment in
Table~\ref{tab:realization_intervention} isolates the evaluation-time
effect of changing the residual realization.

\subsection{\pencilchange{Native Realizations and Solver Sensitivity}}
\label{app:followup_solver_sensitivity}

\begin{table}[!t]
\pencilchangecolor
\centering
\small
\begin{tabular}{lcc}
\toprule
Benchmark & Direct & Canonical \\
\midrule
Darcy & $0.00597$ & $\mathbf{0.00574}$ \\
NS ($\nu=0.01$) & $\mathbf{0.0953}$ & $0.0954$ \\
NS ($\nu=0.001$) & $\mathbf{0.1318}$ & $0.1327$ \\
Airfoil & $0.0354$ & $\mathbf{0.0300}$ \\
\bottomrule
\end{tabular}
\caption{\pencilchange{Mean test relative $L^2$ over three training seeds for the two
native \ours realizations. Bold denotes the realization selected by
validation. Each column uses separately trained checkpoints.}}
\label{tab:followup_native_realizations}
\end{table}

Table~\ref{tab:followup_native_realizations} reports test errors for both
realizations, each trained and evaluated with its own map. For each
realization, we use the validation-best checkpoint from each of three
seeds, then use the three-seed validation mean to make one choice per
benchmark, as specified in Section~\ref{app:realization_selection}.
The selected results in Table~\ref{tab:main_results} follow this rule.
The two candidates require two sets of three training runs. FNO-DEQ uses a
single set of three runs because the two maps coincide at $(M,S,B)=(I,I,0)$
for the same relaxation.

In a separate five-seed solver sensitivity study, we gave FNO-DEQ and
\ours the same nine relaxation and Anderson ridge candidates. Each
method selected its own solver setting by validation error, using $500$
samples on NS ($\nu=0.01$) and $200$ on Airfoil. Anderson history and
mixing were fixed at $5$ and $1$. At the selected settings, the mean test
error reductions over FNO-DEQ were $5.4\%$ on NS and $21.2\%$ on Airfoil.
On Airfoil, both methods selected their default solver settings.

\subsection{\pencilchange{Exact Equilibria and Finite Solver Diagnostics}}
\label{app:followup_finite_diagnostics}

For the equivalent realizations in Section~\ref{sec:fixed_point_realization},
Table~\ref{tab:realization_intervention} holds the weights, inputs, initial
state, and Anderson settings fixed while changing the map. Its prediction
differences are measured at finite budgets. Independently trained
checkpoints can also differ in their equilibrium relation. A separate
prediction gain at exact equilibria has yet to be established.

To compare solver budgets, we also record how many forward steps \ours needs to match the error of FNO-DEQ for each seed. The mean is $15.4$ steps on Navier--Stokes ($\nu=0.01$) and $21.6$ on Airfoil, compared with the respective FNO-DEQ budgets of $16$ and $32$. These are step counts. Wall-clock times also depend on the cost per step.

\begin{table}[!t]
\pencilchangecolor
\centering
\small
\setlength{\tabcolsep}{3pt}
\begin{tabular}{lcc}
\toprule
Method & Success (\%) & Capped NFE \\
\midrule
FNO-DEQ & $84.00\pm13.11$ & $279.47\pm66.13$ \\
\ours & $98.67\pm1.15$ & $215.21\pm27.30$ \\
\bottomrule
\end{tabular}
\caption{\pencilchange{Forward-reference results on NS ($\nu=0.01$) at tolerance
$10^{-8}$. Entries are means $\pm$ sample SD over three training seeds.
The Direct/Canonical swap in Table~\ref{tab:strict_reference} uses a
separate protocol.}}
\label{tab:followup_forward_reference}
\end{table}

Under the strict NS reference protocol in
Section~\ref{app:reference_protocol}, the Direct map succeeds on
$40/50$, $50/50$, and $43/50$ samples in seeds 0, 1, and 2. The Canonical
map reaches the $512$-NFE cap on all $50$ samples in each seed
(Table~\ref{tab:strict_reference}). Each count uses the native residual
criterion at tolerance $10^{-10}$.
Table~\ref{tab:followup_forward_reference} gives the separate
forward-reference diagnostic across two independently trained models.
The forward tolerance there is $10^{-8}$, and the table summarizes
$50$ validation samples per seed for three seeds.

On Airfoil we also summarize the spectrum of the residual Jacobian
$A_P=M-SJ_G$ near the approximate state returned at the native budget
$K=32$. We run 12 Arnoldi steps and average the largest observed Ritz
modulus per state over five validation samples per seed. The three-seed
mean $\pm$ sample SD is $1.09\pm0.03$ for FNO-DEQ and $1.18\pm0.03$ for
\ours. Common positive scaling of $M,S,B$ preserves the effective
coefficients and scales $A_P$, so these values describe the chosen
residual representation. The local unaccelerated iteration Jacobians
are $I-\tau_f A_P$ and $I-\tau_f M^{-1}A_P$ for Direct and Canonical,
respectively. A possible penalty targets the associated norm above a
threshold $q<1$. The measured one-step amplification norms in
Section~\ref{sec:estimator_validation} characterize the unaccelerated map
locally. Table~\ref{tab:realization_intervention} measures the accelerated
trajectories directly.

\subsection{\pencilchange{Airfoil Realization, Tolerance, and Conditioning Audit}}
\label{app:airfoil_dec2_solver_audit}

\paragraph{\pencilchange{Fixed checkpoints and evaluation states.}}
We use six Airfoil checkpoints trained separately from those in
Table~\ref{tab:operator_telemetry}, with seeds $0,1,2$ for each of Direct and Canonical.
For each seed, both evaluation realizations
use the same $50$ fixed validation cases, zero initialization, and frozen
weights. No training or checkpoint reselection is performed.
The native prediction diagnostic uses FP32, batch size $1$, and the
archived native stopping and best-iterate return rule at forward budget
$K=32$. Each native solve uses $32$ core-map evaluations. The subsequent
common-residual check uses one additional evaluation, recorded
separately from solver NFE.

\begin{table}[!t]
\pencilchangecolor
\centering
\small
\setlength{\tabcolsep}{2.5pt}
\begin{tabular}{@{}lcc@{}}
\toprule
Training map & Direct evaluation & Canonical evaluation \\
\midrule
Canonical & $0.037524\pm0.006178$ & $0.025344\pm0.002209$ \\
Direct & $0.030514\pm0.002956$ & $0.033699\pm0.004129$ \\
\bottomrule
\end{tabular}
\caption{\pencilchange{Native Airfoil crossover at $K=32$: validation relative $L^2$,
mean $\pm$ sample SD across three training seeds.
Each checkpoint is evaluated using both maps on the same $50$ cases.
The map preferred at this budget depends on the training realization.}}
\label{tab:airfoil_dec2_native_crossover}
\end{table}

Table~\ref{tab:airfoil_dec2_native_crossover} reports prediction error
after averaging the $50$ cases within each seed, followed by the
mean and sample standard deviation across the three training seeds.
For Canonical-trained checkpoints, Canonical evaluation has lower error
in all three seed pairs. For Direct-trained checkpoints, Direct
evaluation has lower error in two of the three pairs. The remaining
seed gives Canonical-minus-Direct error $-0.000103$.
Within each training row, the comparison changes the evaluation
realization at fixed weights. Between rows, the checkpoints were
trained separately.

\paragraph{\pencilchange{One common residual criterion.}}
Write $R_P(z)=Mz-SG_\theta(z;h)-Bh$, as in
Eq.~\eqref{eq:pencil_deq}, and
$T_C(z)=M^{-1}(SG_\theta(z;h)+Bh)$.
We evaluate both realizations using
\begin{equation}
r_{\mathrm{com}}(z)=
\frac{\lVert M^{-1}R_P(z)\rVert_2}
{\max\{\lVert z\rVert_2+\lVert T_C(z)\rVert_2,10^{-12}\}} .
\label{eq:airfoil_dec2_common_residual}
\end{equation}
The norms include the full latent state. This is a solver-residual
diagnostic, separate from the masked prediction-error metric.
The maps are $T_D(z)=z-R_P(z)$ and $T_C(z)=z-M^{-1}R_P(z)$,
with forward relaxation fixed to $1$.

The tolerance audit uses FP64/complex128, zero initialization, and
Anderson history $5$, ridge $10^{-4}$, and mixing $1$, with a cap of
$512$ core-map evaluations. The mass solve uses no jitter or fallback.
For each checkpoint, case, and evaluation map, a single trace runs
until $r_{\mathrm{com}}\le10^{-10}$ or the cap. We then read the first
attainment of each tolerance in
$\{10^{-3},10^{-6},10^{-8},10^{-10}\}$ from that trace.
Thus the four tolerance columns are first-passage measurements,
not four independently rerun solves. The recorded actual NFE is the
cost of the full trace. First-passage NFE is recorded separately.

\begin{table*}[!t]
\pencilchangecolor
\centering
\small
\setlength{\tabcolsep}{6pt}
\begin{tabular}{@{}llcccc@{}}
\toprule
Training & Evaluation
& $10^{-3}$ & $10^{-6}$ & $10^{-8}$ & $10^{-10}$ \\
\midrule
Canonical & Canonical
& \shortstack{$(50,50,50)$\\$150/150$}
& \shortstack{$(50,50,47)$\\$147/150$}
& \shortstack{$(46,50,37)$\\$133/150$}
& \shortstack{$(19,29,22)$\\$70/150$} \\
Canonical & Direct
& \shortstack{$(50,50,50)$\\$150/150$}
& \shortstack{$(7,12,0)$\\$19/150$}
& \shortstack{$(0,0,0)$\\$0/150$}
& \shortstack{$(0,0,0)$\\$0/150$} \\
Direct & Canonical
& \shortstack{$(50,49,49)$\\$148/150$}
& \shortstack{$(49,46,9)$\\$104/150$}
& \shortstack{$(40,32,5)$\\$77/150$}
& \shortstack{$(22,16,0)$\\$38/150$} \\
Direct & Direct
& \shortstack{$(50,47,48)$\\$145/150$}
& \shortstack{$(37,26,10)$\\$73/150$}
& \shortstack{$(2,2,0)$\\$4/150$}
& \shortstack{$(0,0,0)$\\$0/150$} \\
\bottomrule
\end{tabular}
\caption{\pencilchange{Airfoil common-criterion first-passage counts within $512$
core-map evaluations. In each cell, the top tuple gives passing cases
for training seeds $(0,1,2)$, out of $50$ cases per seed. The bottom
entry pools the counts out of $150$.
All requested cases are included in the denominators.
The four thresholds are evaluated on the same FP64 trace for each case.
The independent training units are the three seeds, not the pooled cases.}}
\label{tab:airfoil_dec2_tolerance_counts}
\end{table*}

There are $600$ FP64 trajectories in total:
two training realizations, three seeds, two evaluation realizations,
and $50$ cases. All completed without nonfinite outputs, mass-solve
errors, or other execution exceptions. The recorded Anderson
coefficient retry and fallback counts are also zero.
Every unmet first-passage criterion is a cap miss rather than an
execution breakdown. In this dataset, first-passage and terminal-state
pass indicators agree at every reported tolerance, although the
first-attainment NFE and the full trace cost differ.

The native FP32 $K=32$ states have a different role.
At $r_{\mathrm{com}}\le10^{-3}$, their passing counts are
$106/150$, $1/150$, $54/150$, and $13/150$ for
Canonical-to-Canonical, Canonical-to-Direct, Direct-to-Canonical,
and Direct-to-Direct, respectively. None of these native states
satisfies the common criterion at $10^{-6}$ or tighter.
These native-budget prediction results and the longer FP64
first-passage audit therefore remain separate measurements.

\begin{table}[!t]
\pencilchangecolor
\centering
\small
\setlength{\tabcolsep}{4pt}
\begin{tabular}{@{}lccc@{}}
\toprule
Training map & Seed & $\sigma_{\min}(M)$ & $\kappa_2(M)$ \\
\midrule
Canonical & 0 & $0.207212$ & $5.959305$ \\
Canonical & 1 & $0.230779$ & $5.329636$ \\
Canonical & 2 & $0.163024$ & $7.239358$ \\
Direct & 0 & $0.290864$ & $4.500695$ \\
Direct & 1 & $0.274095$ & $4.583959$ \\
Direct & 2 & $0.242920$ & $5.051163$ \\
\bottomrule
\end{tabular}
\caption{\pencilchange{Conditioning of $M$ in the Airfoil crossover and FP64 tolerance experiments. These checkpoints were trained separately from those in Table~\ref{tab:operator_telemetry}.}}
\label{tab:airfoil_dec2_mass_conditioning}
\end{table}

\paragraph{\pencilchange{Checkpoint conditioning.}}
Table~\ref{tab:airfoil_dec2_mass_conditioning} gives the singular-value
diagnostics of the actual FP32 forward mass matrix, converted to FP64
before SVD. Across Canonical-trained checkpoints,
$\sigma_{\min}(M)=0.200338\pm0.034397$ and
$\kappa_2(M)=6.176100\pm0.973144$.
For Direct-trained checkpoints, the corresponding values are
$0.269293\pm0.024330$ and $4.711939\pm0.296712$.
The criterion-attainment differences in
Table~\ref{tab:airfoil_dec2_tolerance_counts} occur despite the
observed mass-matrix condition numbers lying between $4.50$ and $7.24$.
This audit distinguishes the conditioning of the learned channel map
from the finite behavior of the nonlinear solver.

\subsection{\pencilchange{Errors in High-Variation Regions}}
\label{app:followup_spatial_errors}

For a spatial diagnostic we fix $50$ validation samples per seed and
evaluate three seeds at the native forward budget. In each sample we use
the top $10\%$ of grid points by target-gradient magnitude, and compute
relative $L^2$ on this region. The region is shared across models. Mean
regional errors (FNO-DEQ/\ours) are $0.13894/0.12646$ on NS ($\nu=0.01$)
and $0.07186/0.06099$ on Airfoil, corresponding to reductions of $9.0\%$
and $15.1\%$. All three seed-level comparisons favor \ours on each task.
The diagnostic measures field prediction error on these regions.

\subsection{\pencilchange{Airfoil Forward-Budget and Execution-Cost Evaluation}}
\label{app:followup_airfoil_budget_cost}

We supplement the Navier--Stokes cost measurements in
Table~\ref{tab:control_cost} with a separate Airfoil follow-up evaluation.
We hold the retrained checkpoints for seeds $0,1,2$ fixed and vary
only the maximum Anderson budget over
$K\in\{8,16,32,64\}$. Here $K$ denotes the configured forward budget,
whereas NFE counts actual map evaluations. Inference uses batch size $16$
and synchronized forward wall time. FNO-DEQ, Adapter-DEQ, B-only,
Root-map-only, and Full Canonical are evaluated in the same timing
session. The operating-point comparisons here use three seeds, while
Table~\ref{tab:followup_airfoil_controls} reports accuracy over five seeds.
Both are follow-up evaluations to Table~\ref{tab:main_results}.

\begin{table}[!t]
\pencilchangecolor
\centering
\small
\setlength{\tabcolsep}{2.5pt}
\begin{tabular}{@{}lcc@{}}
\toprule
Method & Relative $L^2$ & \shortstack{Time\\(ms/sample)} \\
\midrule
FNO-DEQ
& $0.032562\pm0.001833$
& $14.965\pm0.121$ \\
Adapter-DEQ
& $0.032342\pm0.003680$
& $16.793\pm0.085$ \\
\ours
& $0.024715\pm0.002340$
& $17.658\pm0.144$ \\
\bottomrule
\end{tabular}
\caption{\pencilchange{Separate native Airfoil follow-up at $K=32$ and batch size $16$.
The \ours realization is Canonical. Entries reproduce the reported
three-seed means and sample standard deviations. All three methods use
the same timing session.}}
\label{tab:followup_airfoil_native_cost}
\end{table}

Full Canonical has the lowest mean prediction error among these five
methods at each evaluated budget. At the native budget $K=32$,
Table~\ref{tab:followup_airfoil_native_cost} gives the comparison with
FNO-DEQ and the parameter-matched Adapter-DEQ. Relative to FNO-DEQ,
\ours reduces mean error by $24.1\%$ with an additional
$2.69$\,ms/sample ($18.0\%$). Relative to Adapter-DEQ, the mean error
reduction is $23.6\%$ with $5.2\%$ more inference time. The latter
comparison allocates the same additional $3C^2$ parameters either to
the transition adapter or to the outer relation. The table reports the
wall times observed at the common budget $K=32$.

At this Airfoil operating point, peak inference memory is
$925.29$\,MiB for FNO-DEQ and $979.97$\,MiB for \ours, an increase of
$5.9\%$. This is inference memory from the follow-up evaluation, kept
separate from the original training-memory measurements.
For example, on the original Navier--Stokes $\nu=0.01$ cost protocol,
\ours has $10.6\%$ lower training peak memory than Adapter-DEQ
(Table~\ref{tab:control_cost}). Parameter count, execution time, and peak
memory therefore quantify different aspects of the model's cost.

\subsection{\pencilchange{Airfoil under Common Inference-Time Budgets}}
\label{app:airfoil_dec2_runtime}

\begin{table*}[!t]
\pencilchangecolor
\centering
\small
\setlength{\tabcolsep}{6pt}
\begin{tabular}{llccc}
\toprule
Budget (ms/sample) & Method & Selected $K$ & Test relative $L^2$ & Time (ms/sample) \\
\midrule
$15$ & FNO-DEQ & $28$ & $0.032231\pm0.001804$ & $12.9148\pm0.0523$ \\
     & Adapter-DEQ & $28$ & $0.032865\pm0.004459$ & $14.4494\pm0.0087$ \\
     & Full Canonical & $26$ & $0.025671\pm0.001497$ & $14.1652\pm0.0030$ \\
\midrule
$18$ & FNO-DEQ & $28$ & $0.032231\pm0.001804$ & $12.9148\pm0.0523$ \\
     & Adapter-DEQ & $28$ & $0.032865\pm0.004459$ & $14.4494\pm0.0087$ \\
     & Full Canonical & $32$ & $0.024715\pm0.002340$ & $17.5158\pm0.0041$ \\
\bottomrule
\end{tabular}
\caption{\pencilchange{Airfoil operating points selected by validation under common
inference-time budgets. Entries are means $\pm$ sample SD across three
training seeds. The same selected FNO-DEQ and Adapter-DEQ observations
appear under both budgets. No selected method exceeds its corresponding
test-time budget, either in the mean or in any seed.}}
\label{tab:airfoil_dec2_runtime}
\end{table*}

We evaluate existing Airfoil checkpoints for seeds $0,1,2$ without new
training. For each method, we test $K\in\{24,26,\ldots,40\}$ on all $200$
validation samples. Under each $15$ or $18$\,ms/sample budget, we choose
the candidate with the lowest three-seed mean validation error among
candidates whose mean validation time fits the budget. Ties favor smaller
$K$. One method-specific $K$ is shared across seeds. The selection and
validation-result hashes are frozen before the new test evaluations.
Earlier test sweeps were already available, so this is a validation-only
operating-point selection on a previously studied test set.

Timing uses the same RTX A6000, FP32, and batch size $16$, with five blocks
of $10$ warm-up and $30$ measured forward passes per condition. CUDA
synchronization bounds each forward call. Inputs are resident on the GPU.
Accuracy uses all $200$ test samples. At $K=32$, verified archived accuracy
is reused after a first-batch reproduction check, while time is measured
anew. Other selected budgets use new full-test evaluations.

\pencilchange{Table~\ref{tab:airfoil_dec2_runtime} reports the selected operating points.}

Adapter-DEQ and Full Canonical each have $2{,}108{,}961$ trainable
parameters. At the $15$\,ms budget, Full reduces mean error relative to
Adapter by $21.9\%$, with measured mean times only $2.0\%$ apart. At the
$18$\,ms budget, the reduction is $24.8\%$, while Full uses $21.2\%$ more
measured time than Adapter. This comparison concerns a common upper
budget. Full has lower error in all three seed pairs at both budgets.
The unadjusted paired-$t$ $95\%$ intervals for Adapter-minus-Full error
are $[-0.003467,0.017855]$ and $[-0.001915,0.018215]$, respectively, and
both include zero. These three-seed comparisons provide descriptive
evidence about the accuracy-time trade-off, with limited statistical
precision.

\subsection{\pencilchange{Resolution Profiling at a Fixed Number of Map Evaluations}}
\label{app:followup_resolution_cost}

The added channel maps have $3C^2$ parameters independently of the
number $N$ of spatial locations. Their repeated application costs
$O(KNC^2)$ for $K$ map evaluations. The input-only term $Bh$ is
computed once per forward pass and reused during the solve.
State and Anderson-history storage scale as $O(NC)$ and $O(HNC)$,
respectively, where $H$ is the history length. Thus these components
scale linearly with $N$ at fixed batch size, $C$, $K$, and $H$.
The backbone, its Fourier transforms, training activations, and
implementation workspaces contribute separately to total execution
cost and peak memory.

\begin{table}[!t]
\pencilchangecolor
\centering
\small
\setlength{\tabcolsep}{3pt}
\begin{tabular}{@{}lcc@{}}
\toprule
\shortstack[l]{Task, realization\\and grid range}
& \shortstack{Time\\overhead (\%)}
& \shortstack{Peak memory\\overhead (\%)} \\
\midrule
\shortstack[l]{NS, Direct\\$128^2$--$1024^2$}
& $12.3$--$17.4$ & $5.2$--$6.6$ \\
\shortstack[l]{Airfoil, Canonical\\$221\times51$--$1768\times408$}
& $15.4$--$19.5$ & $4.6$--$6.6$ \\
\bottomrule
\end{tabular}
\caption{\pencilchange{Inference overhead relative to FNO-DEQ, reported
as min--max ranges across grid sizes. Each forward pass uses $16$ solver-map
evaluations, including two initial evaluations.}}
\label{tab:followup_resolution_overhead}
\end{table}

\pencilchange{We profile frozen seed-1 checkpoints on eight validation
inputs per task, bilinearly interpolated to each grid. We compare FNO-DEQ
with Pencil-DEQ Direct on Navier--Stokes ($\nu=0.01$) and Canonical on
Airfoil, using the native Anderson solver with early stopping disabled
and returning the minimum-residual iterate. We use batch size $1$ and
FP32/complex64 on RTX A6000 GPUs. Per method and grid, we use $10$
warm-up passes, $20$ CUDA-synchronized full-forward timings, and $8$
measurements of total peak allocated GPU memory.
Table~\ref{tab:followup_resolution_overhead} reports the overhead
relative to FNO-DEQ.}
At the largest Navier--Stokes grid, the additional time and peak memory
are $114.0$\,ms/sample and $260.5$\,MiB. At the largest Airfoil grid,
the corresponding additions are $91.4$\,ms/sample and $180.9$\,MiB.
Across the tested grids, additional peak memory increases approximately
with grid-point count, while its relative overhead remains between
$4.6\%$ and $6.6\%$ across the two sweeps.

For Canonical inference with fixed weights, factoring the shared
$C\times C$ matrix $M$ once and reusing the factorization within a
forward solve would require $O(C^3+KNC^2)$ mass-solve work.
This is an implementation optimization suggested by the shared
structure. Profiling Fourier transforms, channel maps, and solver
operations separately is a further direction for reducing the
observed high-resolution overhead.

\subsection{\pencilchange{A Structurally Nonsingular Mass Map}}
\label{app:bounded_mass_design}

The measured nonsingularity of selected checkpoints
(Table~\ref{tab:operator_telemetry}) can be complemented by an
architectural constraint in future variants. For any trainable
$W\in\mathbb{R}^{C\times C}$, consider
\begin{equation}
M=I+E,\qquad
E=\frac{\rho W}{1+\lVert W\rVert_F},
\qquad 0<\rho<1 .
\label{eq:bounded_mass_design}
\end{equation}
Since $\lVert W\rVert_2\le\lVert W\rVert_F$,
\begin{equation}
\lVert E\rVert_2
\le \frac{\rho\lVert W\rVert_F}{1+\lVert W\rVert_F}
<\rho .
\label{eq:bounded_mass_perturbation}
\end{equation}
The singular-value perturbation bounds then give
\begin{align}
\sigma_{\min}(M)&\ge 1-\rho>0, \\
\sigma_{\max}(M)&\le 1+\rho, \\
\kappa_2(M)&\le\frac{1+\rho}{1-\rho}.
\label{eq:bounded_mass_condition}
\end{align}
Thus the Canonical solve is well-defined for every finite $W$,
and $W=0$ recovers identity initialization. An alternative is
$M=LL^\top+\delta I$ with $\delta>0$, which additionally restricts
$M$ to be symmetric positive definite. These proposed constructions
offer structural guarantees for future training runs.

\subsection{\pencilchange{Efficient Spatially and Frequency-Dependent Coefficients}}
\label{app:structured_coefficient_extensions}

The shared maps used here cannot assign independent coefficients to
each location or frequency. Fully independent dense maps at $N$
locations would require $3NC^2$ parameters. A more compact spatial
extension uses a shared low-rank basis:
\begin{equation}
T(p)=T_0+\sum_{j=1}^{q}a_j(p)U_jV_j^\top,
\qquad U_j,V_j\in\mathbb{R}^{C\times r}.
\label{eq:low_rank_spatial_coefficients}
\end{equation}
Here $T$ can be a channel map, and the coefficients $a_j(p)$ are
generated by fixed coordinate bases or a small shared coordinate
network. The low-rank factors add $O(qCr)$ parameters and
$O(NqCr)$ application work, in addition to the shared dense term
$T_0$ and the coefficient generator. No full dense matrix needs to be
stored separately at each location.

Frequency dependence can similarly use coefficients shared within a
fixed set of Fourier-mode groups, with diagonal or low-rank channel
maps within each group. Fixing the number of bases or groups, their
rank, and the generator size keeps the additional parameter count
independent of grid resolution, although computation and activations
still grow with the grid. Keeping $M$ shared while extending $S$ and
$B$ preserves a single shared Canonical mass solve. These extensions
retain the existing backbone and solver interfaces while expanding
the coefficient model.

\subsection{\pencilchange{Additional Tasks and DEQ Backbones}}
\label{app:additional_transfer_checks}

We test the same outer-equation parameterization on additional PDE
tasks and on multiscale and attention-based DEQs. These experiments use
separate training cohorts from the main benchmarks. We report results
for individual configurations or aggregate across seeds, as indicated.

\begin{table}[!t]
\pencilchangecolor
\centering
\small
\setlength{\tabcolsep}{4pt}
\begin{tabular}{lcc}
\toprule
Task & FNO-DEQ & \ours \\
\midrule
Plasticity & $0.00871$ & $\mathbf{0.00800}$ \\
Elasticity, seed 1 & $0.0481$ & $\mathbf{0.0468}$ \\
\bottomrule
\end{tabular}
\caption{\pencilchange{Additional configuration-level PDE checks, reported as test
relative $L^2$ error. The \ours entries use Canonical. The displayed
reductions are approximately $8.1\%$ for Plasticity and $2.7\%$ for
Elasticity (seed~1 only).}}
\label{tab:additional_pde_transfer_checks}
\end{table}

\paragraph{\pencilchange{Additional PDE tasks.}}
We evaluate Canonical \ours on Plasticity and Elasticity
(Table~\ref{tab:additional_pde_transfer_checks}). Plasticity predicts
fields over two spatial axes and a time axis, and the table reports the
error for the evaluated configuration. For Elasticity, we report only
the paired results for seed~1.

\begin{table}[!t]
\pencilchangecolor
\centering
\small
\setlength{\tabcolsep}{4pt}
\begin{tabular}{lc}
\toprule
Model & Top-1 error (\%) \\
\midrule
MDEQ & $14.99 \pm 0.77$ \\
\ours & $\mathbf{14.81 \pm 0.11}$ \\
\bottomrule
\end{tabular}
\caption{\pencilchange{CIFAR-10 transfer with a multiscale DEQ backbone. Values are
means and sample standard deviations over three training seeds in the
$50$-epoch experiment.}}
\label{tab:mdeq_transfer_checks}
\end{table}

\paragraph{\pencilchange{MDEQ on CIFAR-10.}}
To test the outer equation on a non-PDE task, we use MDEQ~\citep{bai2020multiscale}
on CIFAR-10~\citep{krizhevsky2009learning}. We train for $50$ epochs
with seeds $0,1,2$, using $45{,}000$ training images and $5{,}000$
validation images, and evaluate on the $10{,}000$ test images.
\pencilchange{For each seed, we select the checkpoint with the lowest
validation error. We select the Direct realization based on its lower
mean validation error across seeds. Table~\ref{tab:mdeq_transfer_checks} shows that
\ours lowers mean test top-1 error by $0.18$ percentage points relative
to MDEQ.}

\begin{table}[!t]
\pencilchangecolor
\centering
\small
\setlength{\tabcolsep}{4pt}
\begin{tabular}{lcc}
\toprule
Task/setting & Transolver-DEQ & \ours \\
\midrule
Airfoil & $0.02729$ & $\mathbf{0.02570}$ \\
\midrule
Elasticity, $41\times41$ Rmesh & $0.5752^{\dagger}$ & $\textbf{0.03515}$ \\
Elasticity, $972$-point mesh & $0.5554^{\dagger}$ & $\textbf{0.03836}$ \\
\bottomrule
\end{tabular}
\caption{\pencilchange{Test relative $L^2$ error with a Transolver backbone. The Airfoil \ours run and both Elasticity comparisons use seed~1. $^{\dagger}$Transolver-DEQ produced identical predictions across test cases within each Elasticity setting.}}
\label{tab:attention_transfer_checks}
\end{table}

\paragraph{\pencilchange{Attention-based DEQ transitions.}}
\pencilchange{We adapt Transolver~\citep{wu2024transolver} to a DEQ and call the resulting model Transolver-DEQ. We keep the transition architecture fixed in its \ours variant (Table~\ref{tab:attention_transfer_checks}). For Airfoil, we report the
seed-1 \ours result on a $221\times51$ grid with an $800/200/200$
train/validation/test split. We completed that run by resuming training
on an RTX 5090. For Elasticity, we use a $41\times41$ Rmesh with a
$1500/250/250$ split and the original $972$-point mesh with a
$1000/200/200$ split. Within each Elasticity setting, both methods use
the same cases and evaluation protocol.}

\pencilchange{For the Airfoil \ours run and both Elasticity comparisons, we use AdamW for $500$ epochs and Anderson acceleration with $K=32$. We select checkpoints by validation error.
We report mean per-example test relative $L^2$ in physical units, using
the domain mask for Airfoil and Rmesh and all points for the original
mesh.}

\pencilchange{In both Elasticity settings, Transolver-DEQ training plateaued despite finite gradients and no skipped updates. Its predictions were identical across test cases within each setting. We therefore treat these two rows of Table~\ref{tab:attention_transfer_checks} as diagnostics of the observed training failure.}

\subsection{\pencilchange{Airfoil Test Error after Tuning}}
\label{app:airfoil_stronger_baseline_checks}

\begin{table}[!ht]
\pencilchangecolor
\centering
\small
\setlength{\tabcolsep}{5pt}
\begin{tabular}{lc}
\toprule
Model & Test relative $L^2$ (\%) \\
\midrule
\multicolumn{2}{l}{This study} \\
\ours & $\mathbf{0.583}$ \\
FNO-DEQ & $0.728$ \\
\midrule
\multicolumn{2}{l}{Published results (DAFNO, Table~3)} \\
eDAFNO & $0.596$ \\
F-FNO & $0.794$ \\
Geo-FNO & $1.65$ \\
\bottomrule
\end{tabular}
\caption{\pencilchange{Airfoil test errors on the $101\times101$ grid. Each DEQ result is the mean over five seeds after separate validation searches over the same $72$ settings. The lower block reports published test errors from \citet[Table~3]{liu2023dafno}.}}
\label{tab:airfoil_tuned_reference_checks}
\end{table}

\pencilchange{Following the Airfoil protocol of \citet{liu2023dafno}, we use a $101\times101$ grid with a reconstructed split of $1{,}000$ training, $100$ validation, and $100$ test cases. This grid and split differ from those in Table~\ref{tab:dataset_details}. We evaluate the same $72$ hyperparameter configurations for FNO-DEQ and \ours. For each model, we select the configuration with the lowest validation error.}

\pencilchange{With each model's selected configuration, we train for $500$ epochs using Adam with coupled weight decay for each seed from $0$ to $4$. We select each checkpoint by validation error and evaluate it on the held-out test cases at $K=32$. We compute relative $L^2$ error in physical units over the fluid region and report the mean across seeds.}

\pencilchange{After tuning both models, mean test error falls from $0.728\%$ for FNO-DEQ to $0.583\%$ for \ours, a relative reduction of $19.9\%$ (Table~\ref{tab:airfoil_tuned_reference_checks}).}

\par
\endgroup

\end{document}